\documentclass[11pt, a4paper]{article}
\usepackage{booktabs, multirow}
\usepackage[margin=2.5cm]{geometry}
\usepackage{graphicx}
\usepackage{caption}
\usepackage{subcaption}
\usepackage{float}
\usepackage{array}
\usepackage{longtable}
\usepackage{authblk}
\usepackage{hyperref}
\usepackage{natbib}
\usepackage{etoolbox}
\usepackage{amsmath}

\usepackage{amssymb}
\usepackage{graphicx}
\usepackage{bm}
\usepackage{algorithm}
\usepackage{algpseudocode}
\usepackage{tabularx}
\usepackage{lineno}

\usepackage{enumitem}
\title{Directed Kernel Regression of Gradient Boosted Decision Tree Margins for Spatiotemporal Forecasting}

\author[1,2,3]{Ethan K. Waters}
\author[2,3]{Kerrie Mengersen}
\author[2,3]{Mahdi Abolghasemi}
\author[1]{Ky L. Mathews}
\author[2,3]{Kate Helmstedt}

\affil[1]{Department of Primary Industries, Toowoomba, QLD 4350, Australia}
\affil[2]{School of Mathematical Sciences, Queensland University of Technology, Brisbane, QLD 4000, Australia}
\affil[3]{Centre for Data Science, Queensland University of Technology, Brisbane, QLD 4000, Australia}

\date{}

\begin{document}

\maketitle

\noindent\textbf{Corresponding author:} Ethan Waters, \href{mailto:ethan.waters@dpi.qld.gov.au}{ethan.waters@dpi.qld.gov.au}\\
\noindent\textbf{Present address:} 203 Tor St, Toowoomba, QLD 4350

\begin{abstract}
Gradient Boosted Decision Trees (GBDTs) perform strongly on tabular data but typically assume that observations are independent and any latent structure in the data will be captured by the features. However, this is often inadequate in spatiotemporal contexts since it overlooks predictive information contained in nearby observations in space and time. We propose KERnel Margin Informed Trees (KERMIT-Boost), a spatiotemporal adaptation of Extreme Gradient Boosting (XGBoost). KERMIT-Boost applies kernel weighted local linear regression to the margins of earlier neighbouring observations to produce spatiotemporally informed margin estimates. A symmetric spatial kernel is combined with an asymmetric temporal kernel so that only past observations contribute to each prediction. In practice, the kernels can be interchanged depending on the context. The contribution of the past neighbourhood is adjusted by a credibility ratio based on effective kernel weights. KERMIT-Boost is first applied post-hoc to an ensemble and then incorporated into the boosting objective to influence tree construction directly. A smoothing operator can be constructed from the observation coordinates and kernel weights independent of the margins, so it can be constructed once and reused across boosting rounds. Predictive performance was evaluated across three real-world spatiotemporal case studies with a focus on pest and disease applications, including forecasting COVID-19 deaths in Europe, fruit fly count in Australia, and spur-throated locust (\textit{Austracris guttulosa}) presence in Australia. The proposed method improved predictive performance relative to XGBoost for all datasets.
\end{abstract}


\noindent\textbf{Abbreviations:} DPI, Department of Primary Industries; XGBoost, Extreme Gradient Boosting; GBDT, Gradient Boosted Decision Trees

\vspace{1em}

\section{Introduction}\label{intro}
Gradient Boosted Decision Trees (GBDTs) are flexible machine learning models that have demonstrated consistently strong performance on tabular data \citep{shwartz2022tabular}. Their ability to capture complex, nonlinear relationships without imposing restrictive parametric assumptions is particularly valuable for spatiotemporal modelling of natural phenomena where predictors may have substantial multicollinearity. Additionally, several GBDT implementations support GPU acceleration \citep{chen2016, lightgb}, potentially reducing computational time relative to conventional spatiotemporal methods such as regression kriging. This computational advantage can be more pronounced for Bayesian methods such as Gaussian processes with non-conjugate response distributions, which require computationally intensive sampling or approximation methods for inference \citep{VecchiaGP, rue2009approximate}. Despite their flexibility, conventional GBDTs typically assume that observations are independent. Failing to incorporate spatial or temporal autocorrelation into the model may result in biased estimates, predictions, or useful predictive information being overlooked \citep{f2007methods, schratz2019hyperparameter}.\\

Consequently, recent research has explored ways to incorporate spatial and spatiotemporal information into tree-based methods to utilise this information but retain the flexibility of GBDTs. Broadly, spatial adaptations can be divided into three categories. The first aims to construct a hierarchy of models in which separate local models are fitted to different subregions \citep{georganos2021, gao2025}. Although these approaches can achieve strong predictive performance, they require sufficient data within every subregion and can be computationally expensive to train. The second group modifies the objective function or parameter estimates to incorporate spatial information into the tree-splitting process and model structure \citep{sigrist2021ktboost, sigrist2022, liu2026, iranzad2022, chen2022does}. Alternatively, the third group applies post-hoc spatiotemporal corrections to GBDT predictions \citep{hu2026, chen2022does}. However, comparisons of equivalent implementations have shown that incorporating the spatiotemporal adaptation into the objective function outperforms applying it as a post-hoc correction \citep{chen2022does, sigrist2022}. Existing extensions of gradient boosting generally consider only spatial dependence \citep{chen2022does, ivanov2021, iranzad2022}. To our knowledge, only Gaussian Process Boosting (GPBoost) has jointly accounted for spatial and temporal dependence in predictions \citep{sigrist2022, VecchiaGP}. Current implementations of GPBoost are limited to stationary covariance functions which can be problematic in large-scale spatiotemporal problems where the dependence structure itself varies substantially over space and time \citep{paciorek2006spatial}. Extending them to non-stationary covariance functions is possible in principle, but would require deriving gradients for the additional covariance parameters and adapting an approximation in which neighbour selection assumes that correlation depends on distance in the same way throughout the domain (Vecchia approximation). Additionally, Gaussian processes for spatial smoothing assume that the sampling locations are fixed or independent of the underlying process. This assumption is violated when preferential sampling occurs or distinct clusters form, such as in the biosecurity case studies in section \ref{sec:case_studies} \citep{diggle2010geostatistical}.\\

To address this, we develop KERnel Margin Informed Trees (KERMIT-Boost), a method that applies kernel regression to the margins of a gradient boosted ensemble, so that each observation is informed by those that preceded it, weighted by their spatiotemporal separation. The method is described for a symmetric spatial kernel and an asymmetric temporal kernel so only observations from the past contribute to any point's prediction. We first apply the correction post hoc to a fitted ensemble before incorporating it into the boosting objective, allowing spatial information to influence tree construction directly. This approach is motivated by the recognition that GBDT predictions may be less reliable when considered in isolation as the state of a location may depend not only on its observed conditions but also on the relative state of nearby locations in space and time. Incorporating neighbouring observations therefore provides contextual information that may not be captured by the available predictors alone. \\

We evaluate the method on three case studies, locust presence in Australia, COVID-19 deaths in Europe, and Fruit fly count in Queensland, Australia. Collectively, these studies illustrate that the method is capable of forecasting processes that spread or change across space and time. Importantly, the datasets arise from different real-world monitoring and reporting processes, resulting in distinct spatial sampling structures: irregular sampling across varying locations, regular sampling at fixed locations, and irregular sampling at temporarily fixed locations. Evaluating the method across these different sampling configurations provides insight into how neighbourhood structure affects the method’s performance. \\

The remainder of this paper is structured as follows. We first review gradient boosted decision trees and kernel regression to outline required concepts and notation (Section 2). We then introduce KERMIT-Boost and the reasoning behind its design (Section 3). Sections 4 and 5 describe the case study datasets and the experimental methodology used to compare KERMIT-Boost against baseline methods. Results are presented in Section 6, followed by a discussion of implications and limitations in Section 7.

\section{Background}\label{Background}

This section introduces the theoretical background required to develop KERMIT-Boost. We first outline gradient boosted decision trees, focusing on the Extreme Gradient Boosting (XGBoost) implementation, followed by kernel regression. These concepts provide the foundation for the proposed spatiotemporal extension. 

\subsection{Gradient Boosted Decision Trees}\label{gbdt}
Consider the standard implementation of XGBoost \citep{chen2016}, with a dataset of $n$ observations and $\mathcal{M}$ number of features. The ensemble model has $T$ number of leaves in a tree, $B$ boosting rounds (number of trees), and where $f_b$ denotes the function learned by the $b$-th tree. Each tree belongs to $\mathcal{F}$, the space of classification and regression trees (CART), where $q$ represents the structure of the tree that maps an input $\mathbf{x_i}$ to the index $q_{(\mathbf{x_i})}$ of the leaf it falls into, which is assigned the weight $w_{ q(\mathbf{x}_i)}$ where, 

\begin{equation*}
    \mathcal{F} = \{f(\mathbf{x}) = w_{q(\mathbf{x})}\}, \quad 
    (q: \mathbb{R}^{\mathcal{M}} \to T,\ w \in \mathbb{R}^T).
    \label{eq:cart}
\end{equation*}

Therefore, for a specific tree indexed by $b$, the vector of leaf weights is denoted by $w_b \in \mathbb{R}^{T_b}$ and the individual contribution of the tree to the prediction for $\mathbf{x}_i$ is given by,
 
\begin{equation}
    f_b(\mathbf{x}_i) = w_{b,\, q_{(\mathbf{x}_i)}}, \qquad f_b \in \mathcal{F}.
    \label{eq:ind_tree_cont}
\end{equation}

The ensemble output is then the sum of the outputs of all $B$ trees,

\begin{align}
     \phi(\mathbf{x}_i) &= \sum_{b=1}^{B} f_b(\mathbf{x}_i)\\ 
    &= \sum_{b=1}^{B} w_{b,\,  q(\mathbf{x}_i)_b},
\end{align}

which serves directly as the final prediction for a regression task. However, for classification, $\phi(\mathbf{x}_i)$ is interpreted as the \emph{margin}, 

\begin{align}
    z_i^{(c)} & \triangleq \phi_k(\mathbf{x}_i) \\
    &= \sum_{b=1}^{B} f_{t,c}(\mathbf{x}_i),
    \label{eq:multiclass_margin}
\end{align}

and class predictions are obtained by passing this margin through a link function. The link function is typically a sigmoid for binary classification, or a softmax for the multiclass case. In the multiclass setting, we denote the margin for class $c$ and sample $i$ as $z_i^{(c)}$, given by an independent ensemble of trees dedicated to that class, so that the predicted probability of class $c$ is given by, 

\begin{equation}
    \hat{p}_i^{(c)} = \frac{\exp\!\left(z_i^{(c)}\right)}{\sum_{c'=1}^{C} \exp\!\left(z_i^{(c')}\right)}
    \label{eq:softmax_probability}
\end{equation}

The final predicted class is given by $\hat{y}_i = \arg\max_k \hat{p}_i^{(c)}$ \citep{chen2016}. 

\subsection{Kernel Regression}\label{kernel_regression}
Kernel regression is a form of nonparametric regression which estimates $\mathbb{E}[Y \mid X = x]$ using a kernel as a weighting function. A foundational kernel regression technique was independently proposed by both \citet{nadaraya1964} and \citet{watson1964}, which is now referred to as the Nadaraya–Watson method

\begin{equation}
   \hat{m}_r(x) = \frac{\sum_{i=1}^{n} K_r(x, x_i)\, y_i}
                       {\sum_{i=1}^{n} K_r(x, x_i)},
    \label{eq:nw_def}
\end{equation}

where $\hat{m}_r(x)$ is the estimate of $\mathbb{E}[Y \mid X = x]$, and $K_h$ is a kernel with bandwidth $r$. However, this estimator can have a large boundary or interior bias from a non-uniform design density \citep{fan1996local, ruppert1994}. The design density bias can be reduced by estimating a local polynomial \citep{ruppert1994, fan1996local} or linear \citep{hallin2004} estimator. This is derived by taking the Taylor series expansion about the target point, truncating at order $p$, and minimising kernel-weighted sum of squares to obtain the coefficients. The Nadaraya–Watson estimator is recovered when the Taylor series expansion is truncated to the zeroth order \citep{fan1996local}.

\section{Kernel Regression of GBDT Margins}\label{gbdt}

To extend gradient-boosted decision trees to spatiotemporal forecasting, we propose Kernel Margin Informed Trees (KERMIT-Boost), a framework that incorporates spatiotemporal dependence into the boosting process. While gradient boosted decision trees provide a flexible framework for capturing complex, nonlinear relationships, their failure to account for spatiotemporal autocorrelation can result in biased predictions. KERMIT-Boost addresses this by incorporating kernel weighted local linear estimators to adjust model margins using observations within local neighbourhoods, allowing the dependence structure to adapt to the spatiotemporal context of each prediction.

\subsection{Neighbourhood Definition}
First, we define a spatiotemporal neighbourhood around an observation in Equation (\ref{eq:neighbourhood}). Each observation is a point $s = (u, v, t)$ in space and time, with spatial coordinates $(u, v)$ and time $t$. A query point of interest is indexed by $i$ and the outcome at point $i$ can be influenced by a set of earlier points that fall within its spatial neighbourhood, $\mathcal{N}(i)$. The points $j \in \mathcal{N}(i)$ are those that can influence $i$, where $s_j = (u_j, v_j, t_j)$ is the location and time of point $j$ and $r$ is the neighbourhood extent. Every observation in the dataset is considered to have a neighbourhood, 

\begin{equation}
    \mathcal{N}(i) = \Big\{\, j \;:\;
        0 < t_i - t_j \le r_t, \;\;
        |v_i - v_j| \le r_{u,v}, \;\;
        |u_i - u_j| \le r_{u,v}
    \,\Big\}.
    \label{eq:neighbourhood}
\end{equation}

The estimated margin of an XGBoost model, $z$, for point $s_i$ can be expressed as $z_i$. A correction can be applied to $z_i$ informed by the margins $z_j$ of past observations $j \in \mathcal{N}(i)$, weighted by the kernel $K(s_i,s_j)$. Without loss of generality, we describe the approach using a canonical spatial and temporal kernel, in which the kernel $K(s_i, s_j)$ is the product of a Gaussian spatial kernel $K_{u,v}(u_i, v_i, u_j, v_j)$ and a Gaussian temporal kernel $K_t(t_i, t_j)$,  

\begin{align}
    K(s_i, s_j) &= K_{u,v}(\mathbf{u}_i, \mathbf{v}_i, \mathbf{u}_j, \mathbf{v}_j) \cdot K_{t}(t_i, t_j)\\
     &= \underbrace{\exp\!\left(
        -\frac{(u_i - u_j)^2 + (v_i - v_j)^2}{2\sigma_{u,v}^2}
      \right)}_{\text{spatial}}
      \cdot
      \underbrace{\exp\!\left(
        -\frac{(t_i - t_j)^2}{2\sigma_t^2}
      \right)}_{\text{temporal}},
    \label{eq:kernel}
\end{align}

where $\sigma_{u,v} > 0$ and $\sigma_t > 0$ are bandwidth parameters controlling the spatial and temporal decay respectively. \\

In practice, the kernel described can be replaced with any that is suitable for the particular problem at hand, and the assumption of separability is not necessarily required. Here, the method is demonstrated with a symmetric Gaussian, truncated to zero beyond a fixed extent $r_{u,v} > 0$ reflecting the plausible spatial range of non-negligible influence \citep{furrer2006covariance, besag1974spatial, besag1995bayesian}. Without this truncation, $\mathcal{N}(i)$ would include every prior observation with non-negligible weight, so its size would grow with the total volume of data collected. The temporal kernel is one-sided to enforce causality, so that only observations from the past contribute to the outcome at point $i$, and it is truncated beyond a fixed temporal window $r_t > 0$. The cutoffs are held at $r_{u,v} = 3\sigma_{u,v}$ and $r_t = 3\sigma_t$, beyond which the Gaussian contributes negligible weight and impact on the result \citep{furrer2006covariance, besag1974spatial, besag1995bayesian}. Truncating each kernel independently, rather than thresholding their product, ensures that spatial and temporal relevance are enforced in their own scale. The neighbourhood $\mathcal{N}(i)$ is then more strictly defined as the set of all observations $j \neq i$ for which $K(s_i, s_j) > 0$, which is finite by construction. The current formulation assumes separability between space and time which may not be appropriate for all applications \citep{cressie1999classes, gneiting2002nonseparable}. However, these kernels can be defined differently on a case-by-case basis as required by the problem.  

\subsection{Kernel-Weighted Margin Estimator}
\begin{figure}[h]
    \centering
    \includegraphics[width=0.7\linewidth]{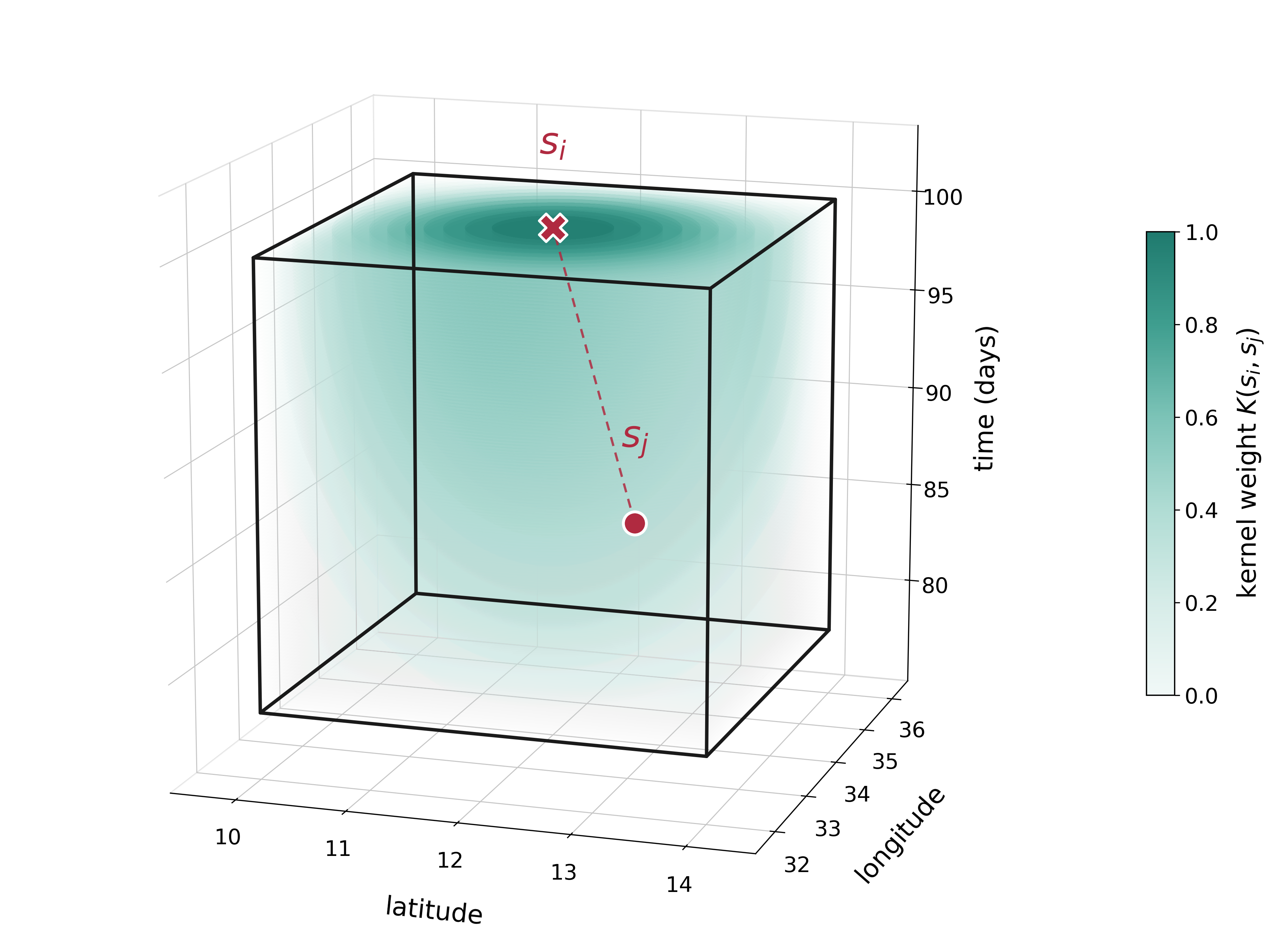}
    \caption{The neighbourhood $\mathcal{N}(i)$ of the query point $s_2$ is outlined in red, centred on $s_2$ in space, extending backwards in time. The query point lies on the front face of the neighbourhood, rather than inside, so it is never a part of its own neighbourhood. Every observation falling inside the three-dimensional neighbourhood contributes to the estimate at $s_2$. Shading indicates the kernel weight $K(s_2, s_1)$ contribution, which decays as a Gaussian in space and in time and is truncated at the boundary of the neighbourhood. Here a single earlier observation $s_1$ falls within the neighbourhood and contributes to the corrected margin at $s_2$, weighted by the shading at its position.}
    \label{fig:kernel_plot}
\end{figure}

Second, we define how the margins $z_j$ of past observations $j \in \mathcal{N}(i)$ inform the margin estimate at the point of interest $z_i$ (Equation \eqref{eq:general_form}). The margin, or output, of an ensemble of gradient-boosted decision trees may be less reliable when considered in isolation for spatiotemporal problems. Consider, for example, a motivating case study of mapping locust infestations in a landscape: the strongest indicator of a locust infestation is the presence of other locusts nearby. Consequently, it would be desirable for predictions to account for relative presence in the surrounding neighbourhood and preceding time periods, without requiring substantial model retraining. This can be achieved by replacing the margin prediction in Equation \eqref{eq:multiclass_margin} with the formulation given in Equation \eqref{eq:general_form}, which smooths the margins from spatially and temporally proximate observations, following a similar mathematical form to the smoothing approach of \citet{huang2020}. The updated margin, $\tilde z$, is a weighted combination of the original margin at point $s_i$ and a kernel-weighted local linear estimate of the neighbourhood margin, $\hat{m}(s_i)$, at the target location, $s_i$. The weighting parameter $\tilde{\alpha}$ controls the relative contribution of the original margin prediction at $s_i$ and the kernel-weighted estimate. Figure~\ref{fig:kernel_plot} illustrates the simplest neighbourhood construction, consisting of a single previous observation $s_1$ relative to the query point $s_2$.

\begin{equation}
    \tilde{z}_i = z_i(1-\tilde{\alpha}) + \tilde{\alpha} \, \hat{m}(s_i)
    \label{eq:general_form}
\end{equation}

 The Nadaraya–Watson estimator (Equation \eqref{eq:nw_def}) can be biased when estimating the margin $z_i$ at the query point $s_i$. Instead, a local linear estimator will be considered, which reduces bias, particularly at neighbourhood boundaries \citep{hallin2004} by accounting for the local slope of the margin surface. This is particularly relevant here because $s_i$ lies on the temporal boundary of $\mathcal{N}(i)$. Although higher-order local polynomials can be fitted, this introduces a trade-off between reducing estimator bias and the need to estimate additional parameters.  \\

To derive the local linear estimator, we first assume that there is an underlying true margin surface in space-time which is approximated by the piecewise-constant predictions of the XGBoost ensemble. The local linear estimator can be derived by assuming that the true margin surface is differentiable, and applying a first-order Taylor series expansion about $s_i$ to obtain an approximation of $m(s_j)$, seen in equation \eqref{eq:taylor}. 

\begin{align}
    m(s_j) &\approx m(s_i) + \nabla m(s_i)^\top (s_j - s_i) \nonumber \\[2pt]
           &= m(s_i)
              + \frac{\partial}{\partial v} m(s_i)\,(v_j - v_i)
              + \frac{\partial}{\partial u} m(s_i)\,(u_j - u_i)
              + \frac{\partial}{\partial t} m(s_i)\,(t_j - t_i).
    \label{eq:taylor}
\end{align}

The spatial and temporal coordinates are measured in different units, so we define bandwidth-scaled offsets $d_j = [\,1, \; \mathcal{U}_j, \; \mathcal{V}_j, \; \tau_j\,]^\top$, in Equation \eqref{eq:offsets}. This ensures parameter estimates of the local linear estimator have comparable magnitudes and that regularisation penalties are applied equally.

\begin{equation}
    \mathcal{U}_j = \frac{u_j - u_i}{r_{u,v}}, \qquad
    \mathcal{V}_j = \frac{v_j - v_i}{r_{u,v}}, \qquad
    \tau_j = \frac{t_j - t_i}{r_t},
    \label{eq:offsets}
\end{equation}

The bandwidth-scaled offsets in Equation \eqref{eq:offsets} can be substituted into the Taylor series expansion in Equation \eqref{eq:taylor} to obtain the local linear estimate of the bandwidth-scaled margin at $s_j$ in Equation \eqref{eq:local_model}. 

\begin{equation}
  m(s_j) = m(s_i)
      + r_{u,v}\,\frac{\partial}{\partial v} m(s_i)\,\mathcal{V}_j
      + r_{u,v}\,\frac{\partial}{\partial u} m(s_i)\,\mathcal{U}_j
      + r_t\,\frac{\partial}{\partial t} m(s_i)\,\tau_j
\label{eq:local_model}
\end{equation}

Let the parameters of the local linear estimator be $\boldsymbol\beta = (\beta_0, \beta_1, \beta_2, \beta_3)^\top$, where

\begin{equation}
\beta_0 = m(s_i), \qquad
\beta_1 = r_{u,v},\frac{\partial}{\partial v} m(s_i), \qquad
\beta_2 = r_{u,v},\frac{\partial}{\partial u} m(s_i), \qquad
\beta_3 = r_t,\frac{\partial}{\partial t} m(s_i).
\label{eq:coefficients}
\end{equation}

The coefficients $\boldsymbol\beta$ are unknown, but can be estimated using ridge-regularised weighted least squares described in Equation \eqref{eq:local_linear} \citep{hoerl1970ridge, hallin2004}. The ridge penalty is controlled by the regularisation parameter $\lambda$, with $I_* = \operatorname{diag}(0,1,1,1)$ ensuring the intercept is unpenalised. Here, \(X_i\) is the design matrix formed by stacking the row vectors \(d_j^\top\) for each \(j \in \mathcal{N}(i)\), where \(d_j\) contains the bandwidth-scaled spatial and temporal coordinates of observation \(j\) relative to \(s_i\). \(W_i = \operatorname{diag}(K(s_i,s_j))\) is the diagonal matrix of corresponding kernel weights, and \(z_{\mathcal{N}(i)}\) is the vector of XGBoost margins for observations within the neighbourhood. The first standard basis vector is denoted by \(e_1 = (1,0,0,0)^\top\) to extract only the intercept from \(\hat{\boldsymbol\beta}_i\), which is the quantity of interest, as shown in Equation \eqref{eq:coefficients}. Although only the intercept is required for the proposed method, the remaining coefficients in \(\hat{\boldsymbol\beta}_i\) can optionally be calculated in practice to examine the local spatial and temporal gradients of the estimated margin surface,

\begin{equation}
    \hat{\boldsymbol\beta}_i
    = \left( X_i^\top W_i X_i + \lambda_i I_* \right)^{-1} X_i^\top W_i \, z_{\mathcal{N}(i)} ,
    \qquad
    \hat{m}(s_i) = e_1^\top \hat{\boldsymbol\beta}_i,
    \label{eq:local_linear}
\end{equation}

 An advantage of this implementation of the local linear ridge regression is that the penalty shrinks only the slope coefficients, which stabilises the solution when a query point only has a few neighbours. As $\lambda_i$ increases, the slopes tend towards zero, and the estimator converges to the local constant Nadaraya–Watson estimator in Equation (\ref{eq:nw_def}). Here $\lambda_i$ scales the global regularisation parameter $\lambda$ by the average diagonal element of $X_i^\top W_i X_i$, so that the penalty grows with the amount of kernel-weighted information in the neighbourhood and sparsely sampled neighbourhoods are not disproportionately penalised. Additionally, the weights applied by $(X_i^\top W_i X_i)^{-1} X_i^\top W_i$ sum to one, so the estimate does not grow with the number of neighbours. Substituting $\boldsymbol\beta_i$ into $\hat{m}(s_i)$ from Equation \eqref{eq:local_linear} gives the margin estimate $\hat{m}(s_i)$ at point $s_i$ in Equation \eqref{eq:smoother_row}.

\begin{align}
    \hat{m}(s_i)
    &= e_1^\top \left( X_i^\top W_i X_i + \lambda_i I_* \right)^{-1}
      X_i^\top W_i \, z_{\mathcal{N}(i)} \\
    &= S_{i\cdot}\,  z_{\mathcal{N}(i)} 
    \label{eq:smoother_row}
\end{align}

Stacking the estimates across all query locations gives $\hat{\boldsymbol m} = Sz$. Each row of $S$ depends only on the bandwidth-scaled coordinate differences between $s_i$ and observations $s_j \in \mathcal{N}(i)$, and the regularisation parameter $\lambda_i$. Therefore, $S$ is independent of the margin vector $z$ and can be precomputed. \\

Having defined the neighbourhood estimate, we next consider the weighting parameter $\tilde{\alpha}$ in Equation (\ref{eq:general_form}). A neighbourhood containing fewer observations provides less reliable information than a densely observed neighbourhood. Without an adaptive weighting parameter, the contribution of the neighbourhood estimate relative to the original margin at $s_i$ is determined solely by the fixed propagation strength $\alpha$. This assigns the same relative weight to neighbourhood information regardless of the amount of information available within the neighbourhood. To account for this variation, we define $\tilde{\alpha}$ as the product of the propagation strength constant, $\alpha$, and a credibility-like weighting term in Equation (\ref{eq:credibility}). This adaptively adjusts the contribution of neighbourhood information according to its estimated credibility. This weighting term is motivated by the form of the Bühlmann credibility ratio \citep{buhlmann1967}, but is not the classical credibility ratio itself. The classical Bühlmann credibility ratio assumes that the random variable is conditionally independent given the latent risk. However, the premise of this method assumes that observations have spatiotemporal autocorrelation and that the true margin at a point $s_i$ is dependent on prior observations $s_j$ where $j \in \mathcal{N}(i)$. Consequently, assumptions of the Bühlmann credibility ratio are unlikely to hold here. Instead, the effective sample size of the kernel weights, $n^{\mathrm{eff}}_i$ in Equation (\ref{eq:effective_sample}) \citep{kish1965}, is utilised in place of $n$, and a hyperparameter $\kappa$ is introduced in place of the variance ratio. 

\begin{equation}
n^{\mathrm{eff}}_i = \frac{\left( \sum_{j \in \mathcal{N}(i)} K(s_i, s_j) \right)^2}{\sum_{j \in \mathcal{N}(i)} K(s_i, s_j)^2},
\label{eq:effective_sample}
\end{equation}

\begin{equation}
\tilde\alpha_i = \alpha  \frac{n^{\mathrm{eff}}_i}{n^{\mathrm{eff}}_i + \kappa},
\label{eq:credibility}
\end{equation}

The parameter $\kappa$ controls the effective sample size required for neighbourhood information to receive substantial weight. It is selected by hyperparameter tuning and is held constant across all neighbourhoods, as a single value is chosen for each model. Kish's effective sample size is used because raw kernel mass does not distinguish between the distribution of weights. For example, the same kernel mass may arise from a single dominant observation or from ten observations with approximately equal weights, despite the latter providing a better estimate of neighbourhood support. Additionally, unlike raw kernel mass, $n^{\mathrm{eff}}_i$ is invariant to rescaling of the kernel weights. Consequently, the credibility ratio can be interpreted as a measure of how suitable the sampling geometry, defined by the points \(s_j \in \mathcal{N}(i)\), is for estimating the local margin surface. Furthermore, it is independent of the margin values themselves and therefore does not assess the credibility of individual margin estimates or how well the local margin surface represents the underlying response. Substituting the adaptive weighting parameter $\tilde{\alpha}$ from Equation \eqref{eq:credibility} into Equation \eqref{eq:general_form} gives the final expression for the spatiotemporally informed margin, \(\tilde{z}\), as shown in Equation \eqref{eq:final_form} \\

\begin{equation}
    \tilde{z}_i = z_i + \alpha \, \frac{n^{\mathrm{eff}}_i}{n^{\mathrm{eff}}_i + \kappa} \left( \hat{m_i} - z_i \right)
    \label{eq:final_form}
\end{equation}

The spatiotemporally informed margin can be interpreted as the XGBoost margin at \(s_i\), adjusted towards the neighbourhood estimate obtained from the local linear estimator. The magnitude of this correction is governed by the credibility of the neighbourhood's sampling geometry and the propagation strength hyperparameter. Equation \eqref{eq:final_form} can be expressed in matrix notation by first defining the local linear estimates across all target locations $\hat{\boldsymbol m} = \begin{bmatrix} \hat m(s_1) & \hat m(s_2) & \cdots & \hat m(s_n) \end{bmatrix}^{\top}$. Padding each row with zeros for observations outside the corresponding neighbourhood, such that \(S_{ij}=0\) for \(j\notin\mathcal{N}(i)\), the estimates are collected as \(\hat{\boldsymbol m}=Sz\), where \(z\) is the full vector of XGBoost margins and \(S\) is a sparse matrix encoding the neighbourhood structure. Similarly, the neighbourhood-specific adaptive weighting parameters \(\tilde{\alpha}_i\) can be collected into a diagonal matrix, $\tilde{A} = \operatorname{diag}(\tilde{\alpha}_1,\ldots,\tilde{\alpha}_n)$. The resulting correction can then be expressed as a single linear operator on the margin vector,

\begin{align}
    \tilde{z} &= Mz,\\
    \text{where}\qquad M &= I+\tilde{A}(S-I).
\end{align}

Like $S$, the operator $M$ is independent of the margin vector $z$, as it is determined entirely by the observation locations, neighbourhood structure, kernel bandwidths, regularisation parameter and propagation strength. Consequently, $M$ can be precomputed and reused across boosting rounds, avoiding the need to recompute the local linear estimates and neighbourhood corrections at each iteration. As $\alpha$ approaches zero, the contribution of the neighbourhood estimate tends towards zero, and the updated margin tends towards the original margin prediction, $z_i$. Therefore, with appropriate validation and tuning, the proposed method should perform no worse than the original implementation. Similarly, as $\sigma$ approaches zero, the kernel weights of neighbouring observations tend to zero, resulting in an empty neighbourhood. The implementation sets the neighbourhood contribution to zero when no neighbours are present to prevent an undefined estimate and again recover the original margin prediction. In its current form, the correction is applied once as a post-hoc adjustment to the output of the fitted ensemble. The following section extends this concept to incorporate the correction into the objective function, allowing the trees to be fitted to a target that accounts for the spatial and temporal smoothing during training.

\subsection{Kernel Regression of Margins in the Objective Function}
Next, we define a new objective function that incorporates the margin correction described by Equation \eqref{eq:final_form} so that tree construction accounts for the influence of kernel weighted margins from spatiotemporally proximate observations. Starting with the regularised objective function defined by \citet{chen2016} where $\Omega(f_b)$ is the regularisation term,

\begin{equation}
   \mathcal{L} = \sum_{i=1}^{n} \ell\big( y_i, z_i\big)
    + \sum_{b=1}^{B} \Omega(f_b), \qquad \text{where} \ \Omega(f_b) = \gamma T + \frac{1}{2}\lambda||w||^2. \label{eq:original_objective}
\end{equation}

The goal is to greedily add a new tree $f_b(x)$ that minimises the objective function in the $b$-th boosting round as described in Equation \eqref{eq:minimise_objective}. This is done by determining the optimal leaf weights for the proposed tree $f_b(x)$ that minimise the objective function for the smoothed margin $\tilde z_i$. The margin correction from Equation \eqref{eq:final_form} can be substituted in place of the original margin in Equation \eqref{eq:original_objective} giving, 

\begin{equation}
   \mathcal{L}^{(b)} = \sum_{i=1}^{n} \ell\big( y_i, \tilde z^{(b-1)} + f_b(x_i)\big)
    + \Omega(f_b), \qquad \text{where} \ \tilde{z}_i = M z_i.  \label{eq:minimise_objective}
\end{equation}

The second-order Taylor Series approximation (Equation \eqref{eq:taylor_series_approx}) of the loss about the margin $\tilde z_i$ can be used to more conveniently optimise the objective function. Here the expansion point is the smoothed margin from the current boosting round, $a=\tilde z_i^{(b-1)}$, and the change is $\Delta\tilde z_i$, so that,

\begin{align}
    f(a + \Delta \tilde z_i) &\simeq f(a)+f^{\prime }(a)\Delta \tilde z_i+\frac{f^{\prime \prime }(a)}{2!}(\Delta \tilde z_i)^{2} \label{eq:taylor_series_approx} \\
    \text{where} &\ f(a) = \ell\big( y_i, \tilde{z_i}^{(t-1)} \big)
\end{align}

To obtain the change in the smoothed margins, $\Delta\tilde z_i$, we first consider how adding a tree $f_b$ affects $\tilde z_i$. The linear operator $M$ maps the vector of original margins to the smoothed margins. The diagonal elements $M_{ii}$ is the contribution of the margin at point $s_i$ to its own smoothed margin, through the identity part of $M$, while $M_{ij}$ for $j\in\mathcal{N}(i)$ is the contribution of a neighbour. Since the tree is added to every margin, $z^{(b)}=z^{(b-1)}+f_b(x)$, and $M$ is linear and independent of the margin, the change in the smoothed margin is,

\begin{align}
    \Delta\tilde z_i &= M_{ii}\, f_b(x_i) + \sum_{j\in\mathcal{N}(i)} M_{ij}\, f_b(x_j).
\end{align}

The tree is fixed within a boosting round and the objective must hold for any $x$. Since we have defined $M = 0$ for any margin that does not contribute to $\tilde z_i$, the sum can be taken over the margins of all $n$ observations without changing the result,

\begin{equation}
    \Delta\tilde z_i = \sum_{l=1}^{n} M_{il}\, f_b(x_l).
    \label{eq:delta_ztilde}
\end{equation}

The Taylor series requires the first and second derivatives of the loss at the expansion point $a=\tilde z_i^{(b-1)}$. The gradient of the loss with respect to the smoothed margin is simply,

\begin{align}
g_{i} &= \frac{\partial\ell\big( y_i, \tilde{z_i}^{(t-1)} \big)}{\partial \tilde z_i} \\ 
    &= \ell^{\prime}\big( y_i, \tilde{z_i}^{(t-1)} \big)
\label{eq:gradient}
\end{align}

Similarly, the Hessian is the second derivative with respect to the smoothed margin,

\begin{align}
h_{i} &= \frac{\partial^2\ell\big( y_i, \tilde{z_i}^{(t-1)} \big)}{\partial \tilde z_i^2} \\ 
    &= \ell^{\prime\prime}\big( y_i, \tilde{z_i}^{(t-1)} \big)  
 \label{eq:hessian}
\end{align}

Squaring the change in the smoothed margin $\tilde z_i$, from Equation \eqref{eq:delta_ztilde}, we index the second summation by $k$ to distinguish it from the first, $l$. However, both indices range over the same margins, giving the curvature of the loss,

\begin{align}
(\Delta \tilde z_i)^{2} &= \Big(\sum_{l=1}^{n} M_{il}f_b(x_l)\Big) \\&=\sum_{l=1}^{n}\sum_{k=1}^{n} M_{ik}M_{il}\,f_b(x_k)f_b(x_l).
\end{align}

With the tree contribution and its effect on the smoothed margins established, we can substitute these expressions, together with the gradient (Equation \eqref{eq:gradient}), and the hessian (Equation \eqref{eq:hessian}) into the Taylor series approximation (Equation \eqref{eq:taylor_series_approx}), giving, 

\begin{align}
    \ell\big( y_i, \tilde{z}_i^{(b-1)}\big) &= \ell\big( y_i, \tilde{z}_i^{(b-1)} \big) + \sum_{l=1}^n \ell^{\prime}\big( y_i, \tilde{z}_i^{(b-1)} \big) M_{il} f_b(x_l) + \sum_{l=1}^n \sum_{k=1}^n f_b(x_k) M_{ik}\ell^{\prime}\big( y_i, \tilde{z}_i^{(b-1)} \big) M_{il} f_b(x_l), \\
    &= \ell\big( y_i, \tilde{z}_i^{(b-1)} \big) +  \sum_{l=1}^n M_{il} g_{i} f_b(x_l) + \sum_{l=1}^n \sum_{k=1}^n \frac{1}{2} f_b(x_k) M_{il} h_{i} M_{ik} f_b(x_l). \label{eq:approximation}
\end{align}

The Taylor series approximation of the loss in Equation \eqref{eq:approximation} can be substituted into the objective function in Equation \eqref{eq:minimise_objective}. The constant, $\ell\big( y_i, \tilde{z}_i^{(b-1)} \big)$ can be removed for simplicity and $\Omega(f_b)$ expanded to give, 

\begin{equation}
    \mathcal{L}^{(b)}
    \simeq \sum_{i=1}^{n} \big[\sum_{l=1}^n M_{il} g_{i} f_b(x_l) + \sum_{l=1}^n \sum_{k=1}^n \frac{1}{2} f_b(x_l) M_{il} h_{i} M_{ik} f_b(x_k)] +    
    \gamma B + \frac{1}{2}\lambda \sum_{\mathcal{T}=1}^{T} w_{\mathcal{T}}^2
    \label{eq:xgboost_loss}
\end{equation}

where the leaf weights of $T$ leaves are indexed by $\mathcal{T}$. \\

The goal is to find the optimal leaf weights, w, that minimise the objective function. Collecting the contributions of every observation $i$ to each point, and then grouping those points by the leaf they fall in, expresses the objective as a function of the leaf weights which can be minimised. We define $\mathcal{I}_\mathcal{T} = \{\, l \mid q(\mathbf{x}_l) = \mathcal{T} \,\}$ as the instance set of leaf $\mathcal{T}$, so that $f_b(\mathbf{x}_l) = w_\mathcal{T}$ for every $l \in \mathcal{I}_\mathcal{T}$, and define $\mathcal{I}_\mathcal{K} = \{\, k \mid q(\mathbf{x}_k) = \mathcal{K} \,\}$ as the instance set of leaf $\mathcal{K}$, so that $f_b(\mathbf{x}_k) = w_\mathcal{K}$ for every $k \in \mathcal{I}_\mathcal{K}$. Substituting these definitions into Equation \eqref{eq:xgboost_loss} we can write the objective function in terms of the leaf weights,

\begin{align}
    \mathcal{L}^{(b)} &= \sum_{i=1}^{n} \Big[ \sum_{\mathcal{T}=1}^{T} w_{\mathcal{T}}\sum_{l\in\mathcal{I}_\mathcal{T}} M_{il}\, g_{i} + \frac{1}{2}\sum_{\mathcal{T}=1}^{T}\sum_{\mathcal{K}=1}^{T} \sum_{l\in\mathcal{I}_\mathcal{T}} \sum_{k\in\mathcal{I}_\mathcal{K}} w_{\mathcal{T}}\, M_{il}\, h_{i}\, M_{ik}\, w_{\mathcal{K}} \Big] + \frac{\lambda}{2}\sum_{\mathcal{T}=1}^{T} w_{\mathcal{T}}^2 + \gamma T \\
    \label{eq:collected_instance_sets}
    &=\sum_{\mathcal{T}=1}^{T} w_\mathcal{T}\sum_{i=1}^n\sum_{l\in\mathcal{I}_\mathcal{T}} M_{il}\,g_i
    +\frac12\sum_{\mathcal{T}=1}^{T}\sum_{\mathcal{K}=1}^{T} w_\mathcal{T}\,w_\mathcal{K}\sum_{i=1}^n\sum_{l\in\mathcal{I}_\mathcal{T}}\sum_{k\in\mathcal{I}_\mathcal{K}} M_{il}\,h_i\,M_{ik}
    +\frac{\lambda}{2}\sum_{\mathcal{T}=1}^{T}w_\mathcal{T}^2+\gamma T .
\end{align}

If we let, 

\begin{equation}
G_{\mathcal T}=\sum_{i=1}^n\sum_{l\in\mathcal I_{\mathcal T}} M_{il}\,g_i, \qquad
\tilde H_{\mathcal T\mathcal K}=\sum_{i=1}^n\sum_{l\in\mathcal I_{\mathcal T}}\sum_{k\in\mathcal I_{\mathcal K}} M_{il}\,h_i\,M_{ik}.
\end{equation}

then Equation \eqref{eq:collected_instance_sets} becomes the quadratic form

\begin{align}
    \mathcal{L}^{(b)}
    &= \sum_{\mathcal{T}=1}^{T} G_{\mathcal{T}}\, w_{\mathcal{T}}
    + \frac{1}{2}\sum_{\mathcal{T}=1}^{T}\sum_{\mathcal{K}=1}^{T} w_{\mathcal{T}}\, \tilde H_{\mathcal{T}\mathcal{K}}\, w_{\mathcal{K}}
    + \frac{\lambda}{2}\sum_{\mathcal{T}=1}^{T} w_{\mathcal{T}}^2 + \gamma T \\
    &= \mathbf{G}^\top \mathbf{w} + \tfrac{1}{2}\,\mathbf{w}^\top\big(\tilde{\mathbf{H}} + \lambda I\big)\mathbf{w} + \gamma T . \label{eq:dense_objective_final}
\end{align}

The Hessian in Equation \eqref{eq:dense_objective_final} is a dense matrix because it couples two points within a neighbourhood. A closed-form solution exists for the optimal leaf weights that minimise the objective function, but the leaves no longer separate. The exact minimiser is the coupled system

\begin{equation}
    \mathbf{w}^\star = -\big(\tilde{\mathbf{H}} + \lambda I\big)^{-1}
                       \tilde{\mathbf{G}},
    \label{eq:coupled_leaf}
\end{equation}

which \citet{iranzad2022} solved with least squares. Since $\tilde{\mathbf{H}}$ depends on the leaf partition it must be reassembled and re-solved for every candidate split. We prefer not to pay that computational cost, and instead replace $\tilde{\mathbf{H}}$ with a diagonal approximation obtained by lumping \citep{Thom2006}, taking $\mathbf{D}$ with $d_j = \sum_l H_{jl}$ so that $\mathbf{D}\mathbf{1} = \mathbf{H}\mathbf{1}$. Substituting this approximation for $M$ into Equation \eqref{eq:hessian} gives the diagonal approximation for $h_l$, 

\begin{equation}
    h_l \approx\sum_{k=1}^{n}\sum_{i=1}^{n} M_{il}\,h_i\,M_{ik}
       = \Big[M^\top\big(\mathbf{h}\odot M\mathbf{1}\big)\Big]_l.
    \label{eq:lumped}
\end{equation}

The exact Hessian,
$\tilde{\mathbf{H}} = \mathbf{M}^\top \operatorname{diag}(\boldsymbol{\ell}'')\,\mathbf{M}$,
is positive semidefinite for any real $\mathbf{M}$ when the loss is convex
($\ell'' \ge 0$) \citep{horn2012matrix}. However, since $\mathbf{M}$ may contain negative entries,
its row-sum lumped approximation is not guaranteed to be non-negative or to
bound the curvature from above, so step sizes may be larger than intended.
We therefore treat it as a heuristic, with step sizes moderated by the
learning rate. Where a guarantee is required, the Cauchy-Schwarz inequality
shows that
$\mathbf{h} = |\mathbf{M}|^\top
(\boldsymbol{\ell}'' \odot |\mathbf{M}|\mathbf{1})$,
where $|\mathbf{M}|$ is the entry-wise absolute value, is non-negative and yields
a diagonal majoriser of $\tilde{\mathbf{H}}$. After writing the gradient in terms of $l$,

\begin{equation}
    g_l = \sum_{i=1}^{n} M_{il}\, g_i = \big[M^\top \mathbf{g}\big]_l.
    \label{eq:point_gradient}
\end{equation}

both the gradient (Equation \eqref{eq:point_gradient}) and hessian (Equation \eqref{eq:lumped}) can be substituted into  Equation \eqref{eq:xgboost_loss} giving,

\begin{align}
    \mathcal{L}^{(b)}
    &\approx \sum_{l=1}^{n}\Big[ g_l\, f_b(x_l) + \frac{1}{2}\, h_l\, f_b(x_l)^2 \Big]
    + \gamma T + \frac{\lambda}{2}\sum_{\mathcal{T}=1}^{T} w_{\mathcal{T}}^2 \nonumber \\
    &= \sum_{\mathcal{T}=1}^{T}\Big[\Big(\sum_{l\in\mathcal{I}_\mathcal{T}} g_l\Big) w_{\mathcal{T}}
    + \frac{1}{2}\Big(\sum_{l\in\mathcal{I}_\mathcal{T}} h_l + \lambda\Big) w_{\mathcal{T}}^2\Big] + \gamma T .
    \label{eq:lumped_objective}
\end{align}

With $\mathbf{H}$ diagonal, the standard result from \citet{chen2016} for the optimal leaf weights applies unchanged,

\begin{equation}
    w_{\mathcal{T}}^\star = - \frac{\sum_{l \in \mathcal{I}_\mathcal{T}} g_l}{\sum_{l \in \mathcal{I}_\mathcal{T}} h_l + \lambda},
    \qquad
    \tilde{\mathcal{L}}_{\mathrm{split}}
    = -\frac{1}{2} \sum_{\mathcal{T}=1}^{T} \frac{\big(\sum_{l \in \mathcal{I}_\mathcal{T}} g_l\big)^2}{\sum_{l \in \mathcal{I}_\mathcal{T}} h_l + \lambda} + \gamma T .
    \label{eq:leaf_value}
\end{equation}

\begin{algorithm}[H]
\caption{Gradient boosting with a smoothed-margin objective}
\label{alg:smoothobj}
\begin{algorithmic}[1]
\Require data $\{(\mathbf{x}_i, y_i, u_i, v_i, t_i)\}_{i=1}^{n}$;
  kernel $K$ with scales $(\sigma_s, \sigma_t)$;
  $\alpha$, $\kappa$, $\lambda$; loss $\ell$; rounds $B$; learning rate $\eta$
\Ensure ensemble $F$
\Statex \textbf{Operator construction (once)}
\State Sort points by $t$ and split into batches $\mathcal{B}_1, \dots, \mathcal{B}_P$
\State $\omega_i \gets 0$, $\omega^{(2)}_i \gets 0$, $X_i^\top W_i X_i \gets \mathbf{0}$ for all $i$
\For{$p = 1, \dots, P$}
  \For{each $j \in \mathcal{B}_p$ and each $i$ with $j \in \mathcal{N}(i)$}
    \Comment{$i$ ranges over all points}
    \State Compute $K(s_i,s_j)$ and $\mathbf{d}_{ij}$
    \State $\omega_i \gets \omega_i + K(s_i,s_j)$, \quad
           $\omega^{(2)}_i \gets \omega^{(2)}_i + K(s_i,s_j)^2$, \quad
           $X_i^\top W_i X_i \gets X_i^\top W_i X_i + K(s_i,s_j)\, \mathbf{d}_{ij} \mathbf{d}_{ij}^{\top}$
  \EndFor
\EndFor
\For{$i = 1, \dots, n$}
  \State $n^{\mathrm{eff}}_i \gets \omega_i^2 / \omega^{(2)}_i$, \quad
         $c_i \gets n^{\mathrm{eff}}_i / (n^{\mathrm{eff}}_i + \kappa)$
  \State $\mathbf{a}_i \gets \bigl(X_i^\top W_i X_i + \lambda s_i I_*\bigr)^{-1} \mathbf{e}_1$,
    \quad $s_i = \tfrac{1}{4}\operatorname{tr}(X_i^\top W_i X_i)$
\EndFor
\State $M_{ii} \gets 1 - \alpha c_i$, \quad
       $M_{ij} \gets \alpha c_i K(s_i,s_j)\, \mathbf{a}_i^{\top} \mathbf{d}_{ij}$ for $j \in \mathcal{N}(i)$
\State $\mathbf{r} \gets M \mathbf{1}$
\Statex \textbf{Boosting}
\For{$b = 1, \dots, B$}
  \State $\tilde{\mathbf{z}} \gets M z$
  \State $\mathbf{g} \gets M^{\top} \ell'(\mathbf{y}, \tilde{\mathbf{z}})$, \quad
         $\mathbf{h} \gets M^{\top} \bigl(\ell''(\mathbf{y}, \tilde{\mathbf{z}}) \odot \mathbf{r}\bigr)$
  \State Fit tree $T_b$ to $(\mathbf{g}, \mathbf{h})$ as in XGBoost
  \State $F \gets F + \eta\, T_b$
\EndFor
\State \Return $F$
\end{algorithmic}
\end{algorithm}

\section{Case Study Datasets}\label{sec:case_studies}
\begin{figure}[h]
    \centering
    \includegraphics[width=0.8\linewidth]{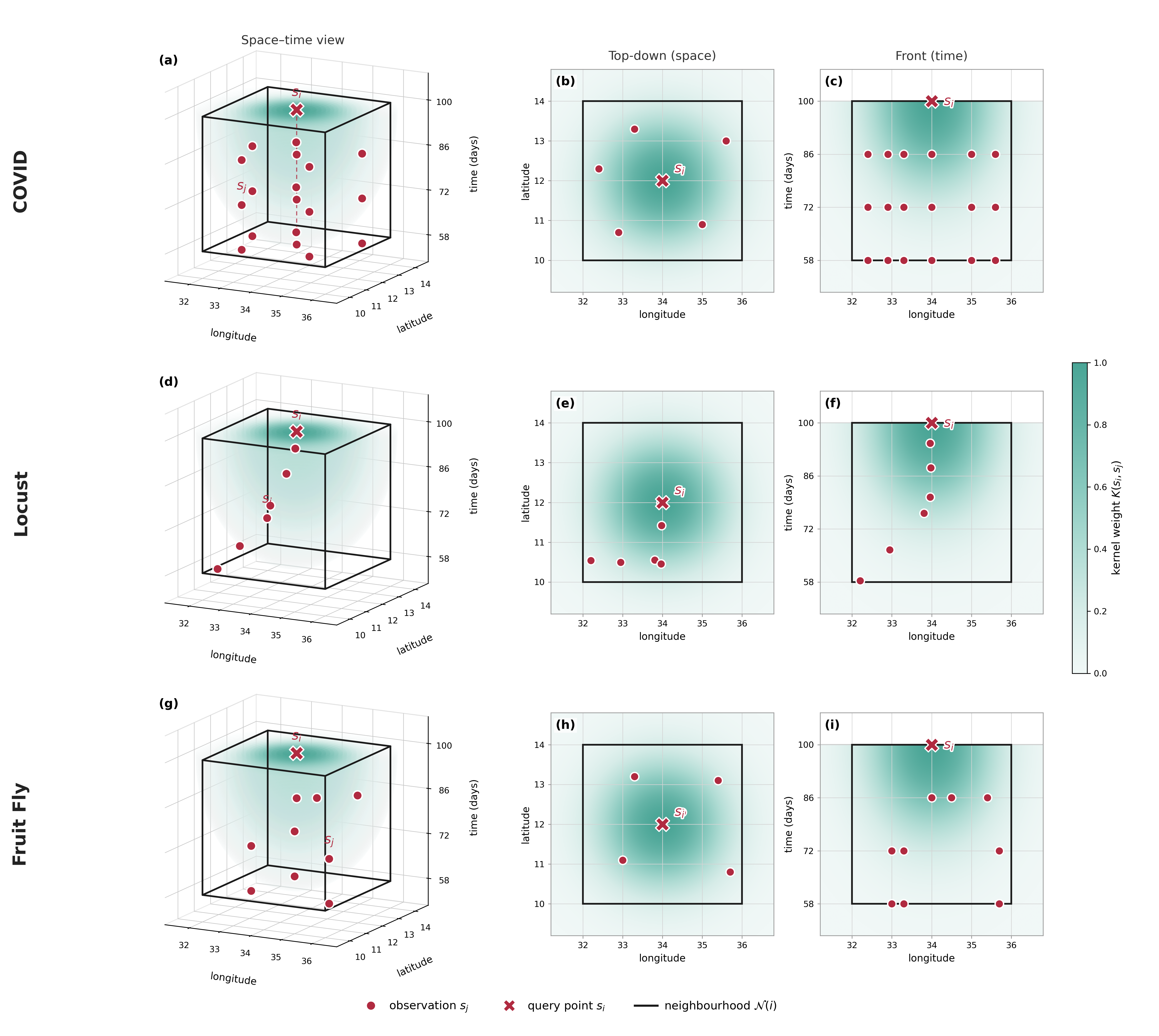}
    \caption{Illustration of example neighbourhoods from datasets with different characteristics: regular sampling at fixed locations (COVID), regular sampling across varying locations (locust), and irregular sampling at temporarily fixed locations (fruit fly). Each neighbourhood $\mathcal{N}(i)$ (black outline) extends backwards in time from the query point $s_i$ (cross), with previous observations (points) weighted by the Gaussian kernel $K(s_i,s_j)$ (shading). The three datasets produce distinct neighbourhood structures, motivating evaluation across all three.}
    \label{fig:dataset_geometry}
\end{figure}

We utilise three real-world datasets, with a focus on pest and disease applications. These datasets represent different observation settings: irregular sampling across varying locations, regular sampling at fixed locations, and irregular sampling at temporarily fixed locations. Figure \ref{fig:dataset_geometry} illustrates how differences in sampling characteristics influence the spatiotemporal structure of the neighbourhoods. Evaluating the method across these different sampling configurations provides insight into how neighbourhood structure affects the performance of the method.

\subsection{Locust Presence}
Locusts are a significant agricultural pest in Australia, with the Australian plague locust (\textit{Chortoicetes terminifera}), the spur-throated locust (\textit{Austracris guttulosa}) and the migratory locust (\textit{Locusta migratoria}) the three main pest species \citep{hunter2004advances}. Outbreaks can significantly damage pastures and cereal crops making coordinated control of their populations by Australian Plague Locust Commission economically justifiable \citep{millist2011benefit}. During a widespread outbreak in 2010-2011, it was estimated that implemented monitoring and insecticide controls avoided a potential loss of \$963 million in that financial year alone \citep{millist2011benefit}.  \\

The dataset collected by the Australian Plague Locust Commission comprises records of adult spur-throated locust (\textit{Austracris guttulosa}) presence across eastern Australia from 1998 to 2025. The objective is to predict a binary response of whether locusts are present at a given location during the subsequent two week period. Reliable forecasts of presence probability allows survey and control teams to prioritise limited resources toward the locations most likely to be infested, so that interventions can be targeted before swarms form and cause damage. Observations were aggregated to a spatial resolution of 0.5 degrees latitude and longitude resulting in an overall prevalence of approximately 40\%. Observations are recorded daily, with all observations collected on the same day treated as a single time step. The surveys are sampled in a preferential non-uniform manner where locust presence is thought most likely to occur with both presence and absence observations recorded. An absence indicates that a location was surveyed but no adult spur-throated locusts were observed. Surveys are primarily conducted from September to March as triangular foot transects of 100m × 50m × 100m. The predictor set includes spatial coordinates, dates, climate data from Scientific Information for Land Owners (SILO) dataset \citep{RN61}, vegetation growth indices \citep{RN58}, and wind conditions \citep{hersbach2020era5}, with the full set of predictors provided in Appendix \ref{ap:predictors}. 

\subsection{COVID-19 Deaths}
Understanding how viruses spread, and having the modelling capabilities to forecast their spread is essential for governments worldwide to adequately prepare and mobilise resources. A recent reminder of this was the COVID-19 pandemic. In this case study, we utilise COVID-19 data from the Google COVID-19 Open-Data Repository \citep{Wahltinez2020} to forecast the number of COVID-19 deaths in each location over the subsequent two-week period. The dataset provides daily epidemiological and covariate data at various levels of aggregation including country, state and city. Sampling locations were restricted to the aggregation level of cities, counties or local equivalent (Aggregation levels 2 and 3) within Europe to provide a relatively dense set of fixed spatial sampling locations. The daily data was aggregated into two-week intervals, with aggregation dates aligned to a common fixed day across all locations. The response was calculated as the total number of deaths during each two-week period, while all predictor variables were aggregated with their first observed value within the period, representing the information available at the beginning of the prediction period. The full set of predictors utilised is provided in Appendix \ref{ap:predictors}.

\subsection{Fruit Fly Abundance}
In Queensland, Australia, the horticulture sector has an estimated farm-gate value of \$4.61 billion \citep{QEAS2025}, but faces ongoing threats to production and market access from pests including the Queensland fruit fly (\textit{Bactrocera tryoni}). Consequently, the Queensland Department of Primary Industries monitors fruit fly populations and has an interest in forecasting their abundance to assess potential risks to agricultural production and trade. Traps are deployed at different locations for a period of time and checked for the number of fruit flies captured at irregular intervals. In this case study, the objective is to predict the number of Queensland fruit fly that would be observed at a given location and time if a trap were checked. Consequently, sampling locations are highly clustered within towns and cities relative to the large distance separating populated areas of Australia. The predictor set includes spatial coordinates, dates, climate data from Scientific Information for Land Owners (SILO) dataset \citep{RN61}, and vegetation growth indices \citep{RN58}, with the full set of predictors provided in Appendix \ref{ap:predictors}.  As with the other forecasting tasks, the effective forecasting horizon is dependent on the continued availability and reliability of the environmental predictors.

\section{Experiment Methodology}
We evaluate the proposed methods across three case studies, locust presence, COVID-19 deaths, and fruit fly abundance. All case studies follow a common experimental protocol, with adaptations to accommodate their distinct sampling structures and response variables. A baseline XGBoost model with lagged spatiotemporal features was implemented. With the same features, the alternative objective function and post-hoc correction implementations of KERMIT-Boost were evaluated against this baseline for each case study. Within each case study, the baseline and adapted models were evaluated under identical conditions. Table \ref{tab:experimental_choices} summarises the datasets and experimental choices which are described in detail in the following section.

\begin{table}[htbp]
\caption{Summary of experimental choices for each dataset.}
\label{tab:experimental_choices}
\small
\renewcommand{\arraystretch}{1.3}
\begin{tabular}{p{3.25cm} p{4cm} p{4cm} p{4cm}}
\toprule \toprule
 & \textbf{Locust} & \textbf{COVID-19} & \textbf{Fruit fly} \\
\midrule
\textbf{Task} & Binary Classification & Regression & Regression \\ 
\textbf{Sample Intervals} & Variable & Fixed (2 weeks) & Variable \\
\textbf{Sample Locations} & Variable & Fixed (Population Centre) & Fixed (Trap Locations) \\ 
\textbf{Forecast origin} & Sample Date Location & Fortnightly per Location & Trap Reading \\ 
\textbf{Forecast horizon}  & 14 Day window (14 Steps) & 14 days (1 Step) & 1 day (1 Step) \\ 
\textbf{Target} & Any Presence $(t, t+14]$ & Count $(t, t+14]$ & Count at $t+1$ \\ 
\textbf{Predictor Lag} & 84 days & 84 days & 84 days \\ 
\textbf{Evaluation scheme} & Rolling Origin & Rolling Origin & Rolling Origin \\
\textbf{Training scheme} & Expanding Window & Expanding Window & Fixed Split \\
\textbf{Dataset length} & 28 years & 2 years & 26 years \\ 
\textbf{Validation Length} & 91 days & 91 days each & 25\% of time axis \\ 
\textbf{Test Length} & 91 days & 91 days each & 25\% of time axis \\ 
\textbf{Validation Sets} & 12 & 3 & 1 \\ 
\textbf{Split Gap} & 99 days & 85 days & 85 days \\ 
\textbf{XGBoost loss} & Log loss & Mean Square Error & Mean Square Error \\ 
\textbf{Tuning metric} & Average Precision & Mean Absolute Error & Mean Absolute Error \\
\bottomrule \bottomrule
\end{tabular}
\end{table}

\subsection{Training Scheme}
\begin{figure}[htbp]
  \centering
  \includegraphics[width=0.8\linewidth]{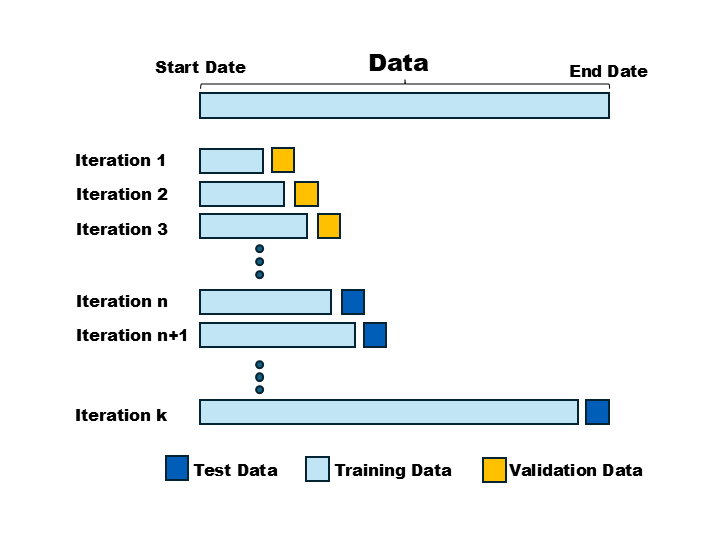}
    \caption{Walk-forward validation methodology for the forecasting case studies.}
  \label{fig:val_approach}
\end{figure}

The validation methodology was broadly consistent across the three case studies but varied where necessary due to differences in dataset size. A rolling origin was adopted as it is widely regarded as the gold standard approach for forecasting problems \citep{tashman2000out}. Where sufficient data were available, as in the Locust and COVID-19 case studies, the rolling origin evaluation employed an expanding training set. This began with an initial training period sufficiently large to fit the first model, followed by a validation period separated from the training set by a temporal gap to prevent overlap from lagged features. The validation set is used to assess model performance and tune machine learning hyperparameters. The training period was then incrementally expanded, creating a new validation period at each step. This process is repeated multiple times to identify the best performing model. Final model performance is subsequently evaluated in a similar walk-forward manner, progressing toward the present day until no unseen data remain (Figure \ref{fig:val_approach}). Although a rolling origin was still implemented for the fruit fly dataset, the expanding training set was not possible with the limited number of observations. Instead, a fixed training set was implemented with observations divided chronologically into training, validation and test splits of approximately 50\%, 25\%, and 25\%, respectively.

\subsection{Hyperparameter Selection \& Metrics}
Hyperparameters were tuned with Optuna \citep{optuna_2019} on the validation set. Optuna iteratively proposes a trial hyperparameter configuration with the Tree-structured Parzen Estimator (TPE) sampler by modeling the distributions of past trials that are performing well and poorly. It uses a successive-halving pruner to stop underperforming trials early so computational resources are focused on promising configurations. There is no standard number of trials for hyperparameter optimisation, with the number typically determined by the available computational budget and dataset size. The number of trials was selected to exceed the default number of startup trials in Optuna's TPE sampler (10). During these initial trials, hyperparameter configurations are sampled randomly to provide an initial set of observations from which the TPE algorithm can guide subsequent sampling \citep{optuna_2019}. Consequently, ten Optuna trials were conducted for each validation set in the walk-forward validation procedure, resulting in 120 trials for the Locust and 30 trials for the COVID-19 case studies. For the QFly case study, 30 trials were conducted with the single validation set. Models were run twenty times with different random seeds to assess the sensitivity of model performance to random initialisation of the sampler. \\

Average precision score was used as the optimisation metric in hyperparameter selection for the classification task because it is threshold independent and is effective regardless of class prevalence. Average precision is the weighted mean of precision across all decision thresholds \citep{powers2020evaluation}, reflecting the trade-off between precision and recall as the classification threshold varies. Consequently, the choice of threshold for generating binary predictions is application specific, depending on the relative importance of precision and recall. Therefore, during validation, multiple candidate thresholds were evaluated to assess performance across different operating points on the precision–recall curve. The F1-score, commonly used in machine learning, represents the harmonic mean of precision and recall \citep{powers2020evaluation}, while the more general $F_\beta$-score, allows their relative weighting to be adjusted through the parameter $\beta$. Candidate thresholds ranging from 0.05 to 0.95, in increments of 0.01, were evaluated for $F_\beta$ scores where $\beta \in [{1, 1.25, 1.5, 1.75, 2, 2.5}]$. For each Optuna trial, $F_\beta$ was calculated on the validation set at each candidate threshold. The threshold achieving the highest score was recorded separately for each validation set and each value of $\beta$. The median of these selected thresholds for each $\beta$ was then used as the final classification thresholds on the test sets. These values progressively increase the emphasis on recall to examine how different precision–recall trade-offs influence classification performance. The regression tasks instead utilised mean absolute error as the optimisation metric in hyperparameter selection. MAE was selected to reduce the influence of extreme prediction errors during hyperparameter selection and provide a more robust assessment of typical predictive performance.

\subsection{Comparing Spatial Aggregation Resolution}
In addition to the prescribed goals of each case study, experiments examined how performance varied with spatial aggregation. Baseline and KERMIT-Boost models were evaluated with locust presence data aggregated to the nearest 0.05°, 0.25°, and 0.5° with grid based binning. The mean predictor values were calculated within each spatial aggregation, and the models were trained with the same methodology described above to assess whether the relative performance of KERMIT-Boost depended on the aggregated resolution of the response.

\subsection{Statistical Tests for Forecast Comparison}
To compare the forecasting performance of any models, the Diebold–Mariano test was employed \citep{diebold1995paring, diebold2015comparing}. The test compares the mean loss differential between models, where losses were aggregated across locations for a given day and random seeds. The null hypothesis assumes that the mean difference in expected loss between the models is zero. This assesses whether one model produces forecasts that are significantly closer to the observed values than the other under the evaluated forecasting conditions. The results indicate differences in practical forecasting performance under the specified experimental setup, rather than establishing that one model is inherently superior under ideal or perfectly estimated conditions. Diebold-Mariano p-values were adjusted for multiple comparisons with Holm-Bonferroni which only assumes that the p-values are valid \citep{holm1979simple}.

\subsection{Computational Cost Comparison}
Computational scaling was assessed by progressively increasing the number of observations and measuring training time for different numbers of kernel edges. A small search space was used to demonstrate that the proposed approach is computationally feasible relative to standard XGBoost, with different realistic kernel parameter combinations listed in table \ref{tab:kernel_trials}. Additionally, GPBoost was evaluated to assess the computational feasibility of applying the same experimental methodology to compare predictive performance across case studies. The values of $\sigma_s$ and $\sigma_t$ in table \ref{tab:kernel_trials} were used for both methods. The GPBoost likelihoods were a Bernoulli likelihood with a logit link for locust occurrence and a negative binomial likelihood for COVID-19 counts. An anisotropic Gaussian covariance function (\texttt{gaussian\_ard}) was used so that temporal and spatial dependence could be assigned different ranges, with the same range applied to latitude and longitude. As exact GP inference scales cubically with the number of observations, a Vecchia approximation with 15 neighbours was used to keep training tractable. This relatively small neighbourhood size was chosen to provide an optimistic estimate of computational cost, compared with the 50 and 500 neighbours used in the original paper \cite{sigrist2022}. The range parameters were fixed for each trial and only the marginal variance was estimated (initial value 1.0). Appendix \ref{ap:pc_env} describes the package versions, operating system and hardware used in the experimentation. 

\begin{table}[h]
\centering
\small
\caption{Kernel parameter combinations tested with increasing neighbourhood size to indicate  computational cost where the absolute neighbourhood size is $3\sigma$.}
\label{tab:kernel_trials}
\begin{tabular}{lcccccc}
\toprule
Trial & $\sigma_s$ ($^\circ$) & $\sigma_t$ (days)   \\
\midrule
1 & 0.5 & 5    \\
2 & 1.0 & 10    \\
3 & 1.5 & 15    \\
\bottomrule
\end{tabular}
\end{table}

\section{Results}
Across all case studies, the modified objective function (KERMIT-Boost) performed better than the baseline XGBoost model (Table \ref{tab:results}). The Diebold-Mariano tests show that the difference in loss between KERMIT-Boost and XGBoost are significantly different from zero. Post-hoc smoothing showed variable performance relative to the baseline XGBoost model, significantly improving performance for the COVID-19 case study, yielding no significant difference for the fruit fly case study, and significantly reducing performance for the locusts case study. \\

\begin{table}[H]
\centering
\caption{Pairwise Diebold-Mariano comparisons of forecasts within case studies. $\Delta$ is the mean of the difference in loss between models A and B, $\pm$ the standard error (SE) across forecast origins. DM is the Diebold-Mariano statistic. $p$-values are Holm-adjusted. Loss is mean square error for COVID-19, mean square error for fruit fly and log loss for locust. Bold and an asterisk indicates that the forecast loss was lower and the difference was significantly different from zero.}
\label{tab:results}
\small
\setlength{\tabcolsep}{4pt}
\resizebox{\textwidth}{!}{%
\begin{tabular}{l ccc ll c ccc}
\toprule
Case study
  & \multicolumn{3}{c}{Mean loss}
  & Model A & Model B
  & Time & $\Delta \pm$ SE & DM & $p$ Value \\
\cmidrule(lr){2-4}
 & KERMIT & XGBoost & Post-hoc & & & steps & & statistic & (Holm) \\
\midrule
\multirow{3}{*}{Locust}
 & \multirow{3}{*}{\textbf{0.42}} & \multirow{3}{*}{0.63} & \multirow{3}{*}{0.76}
 & \textbf{KERMIT*} & XGBoost
 & \multirow{3}{*}{1815}
 & $0.208 \pm 0.014$ & $14.84$ & $<0.001$ \\
 & & & & \textbf{KERMIT*} & Post-hoc
 & & $0.134 \pm 0.006$ & $18.52$ & $<0.001$ \\
 & & & & Post-hoc & \textbf{XGBoost*}
 & & $-0.342 \pm 0.018$ & $-23.51$ & $<0.001$ \\
\midrule
\multirow{3}{*}{COVID-19}
 & \multirow{3}{*}{\textbf{22.30}} & \multirow{3}{*}{28.76} & \multirow{3}{*}{24.90}
 & \textbf{KERMIT*} & XGBoost
 & \multirow{3}{*}{30}
 & $6.46 \pm 1.71$ & $3.77$ & $<0.01$ \\
 & & & & \textbf{KERMIT*} & Post-hoc
 & & $2.60 \pm 0.90$ & $2.88$ & $0.020$ \\
 & & & & \textbf{Post-hoc*} & XGBoost
 & & $3.85 \pm 1.32$ & $2.93$ & $0.020$ \\
\midrule
\multirow{3}{*}{Fruit fly}
 & \multirow{3}{*}{\textbf{443.90}} & \multirow{3}{*}{582.96} & \multirow{3}{*}{672.87}
 & \textbf{KERMIT*} & XGBoost
 & \multirow{3}{*}{127}
 & $139.06 \pm 33.99$ & $4.09$ & $<0.001$ \\
 & & & & \textbf{KERMIT*} & Post-hoc
 & & $228.97 \pm 71.52$ & $3.20$ & $<0.001$ \\
 & & & & Post-hoc & XGBoost
 & & $-89.90 \pm 74.9$ & $-1.20$ & 0.232 \\

\bottomrule
\end{tabular}
}
\end{table}

\begin{figure}[H]
  \centering
  \includegraphics[width=0.8\linewidth]{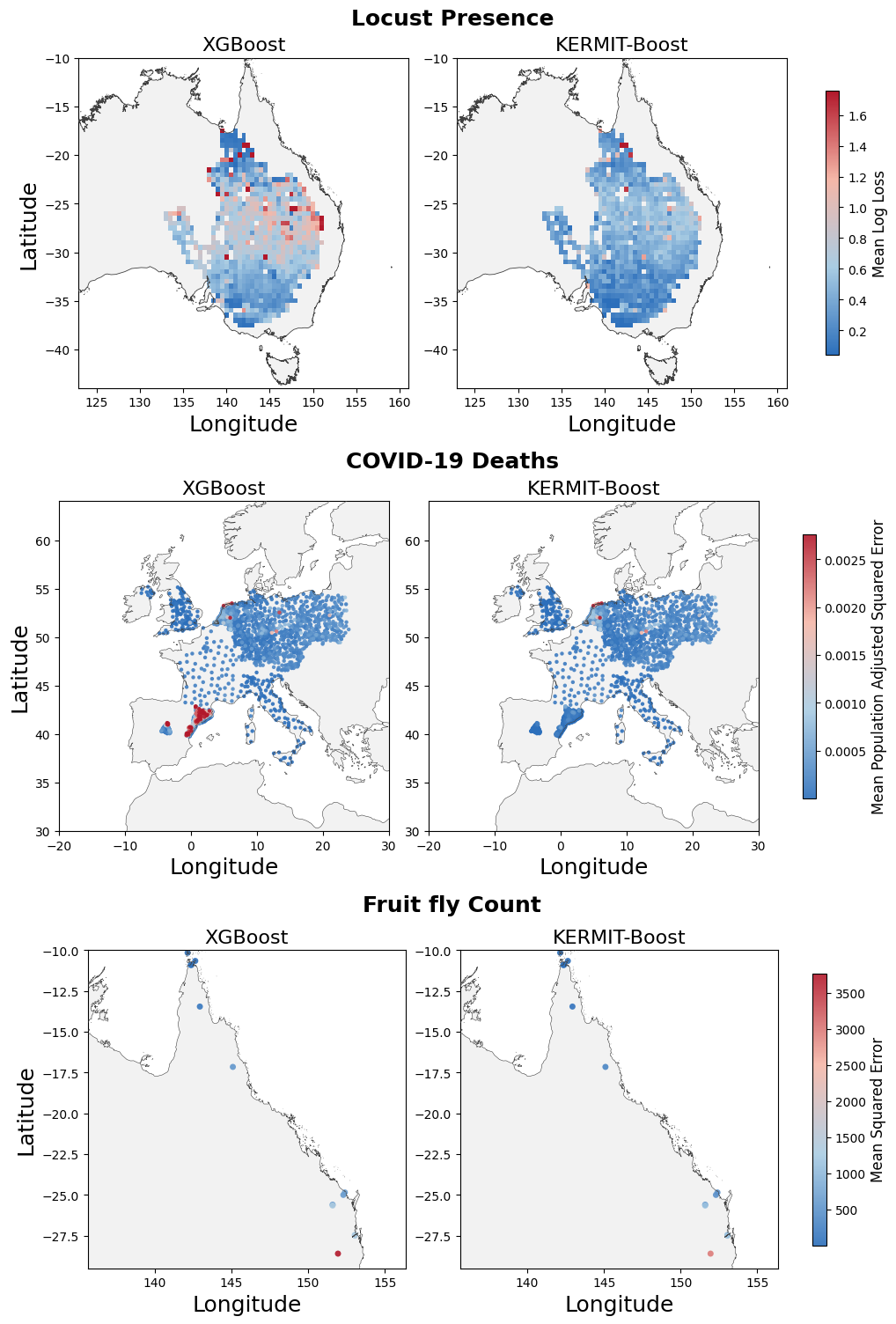}
    \caption{Spatially aggregated loss over time for baseline XGBoost and KERMIT-Boost. Loss is aggregated to 0.5° resolution for the locust case study and 0.05° for all others. Blue indicates lower loss, while red indicates higher loss.}
  \label{fig:loss_spatial_comparison}
\end{figure}

The spatially aggregated loss in Figure \ref{fig:loss_spatial_comparison} highlights improvements in regions of relatively poor baseline performance across the case studies. These improvements are evident across diverse sampling structures, occurring both along the boundaries of the sampling region and throughout central Australia in the locust case study. Similarly, the COVID-19 case study shows improved performance across the two distinct regions of Spain. The variation in sampling structures across and within the case studies highlights the flexibility of the proposed method in accommodating diverse spatial configurations.

\begin{figure}[htbp]
    \centering
    \begin{subfigure}[b]{0.49\textwidth}
        \centering
        \includegraphics[width=\textwidth]{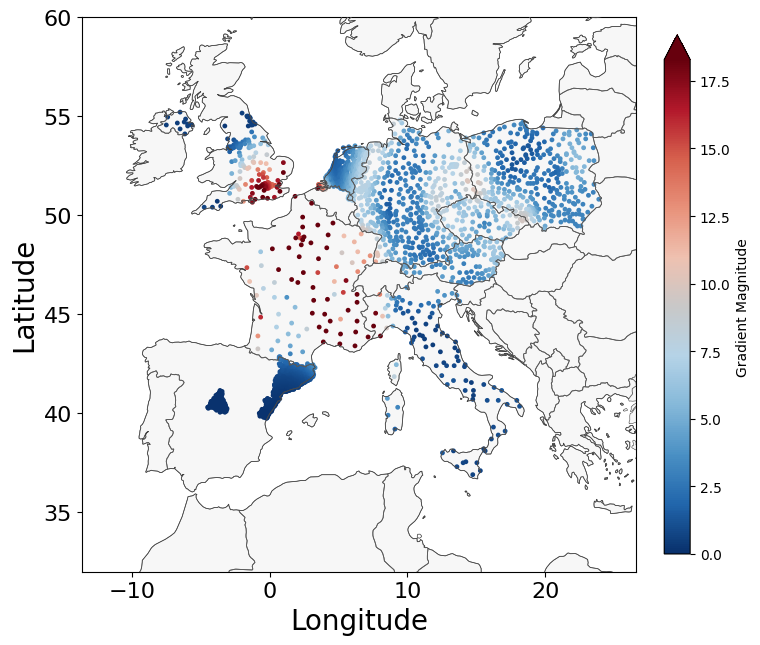}
        \caption{COVID-19}
        \label{fig:gradient_mag_covid}
    \end{subfigure}
    \hfill
    \begin{subfigure}[b]{0.49\textwidth}
        \centering
        \includegraphics[width=\textwidth]{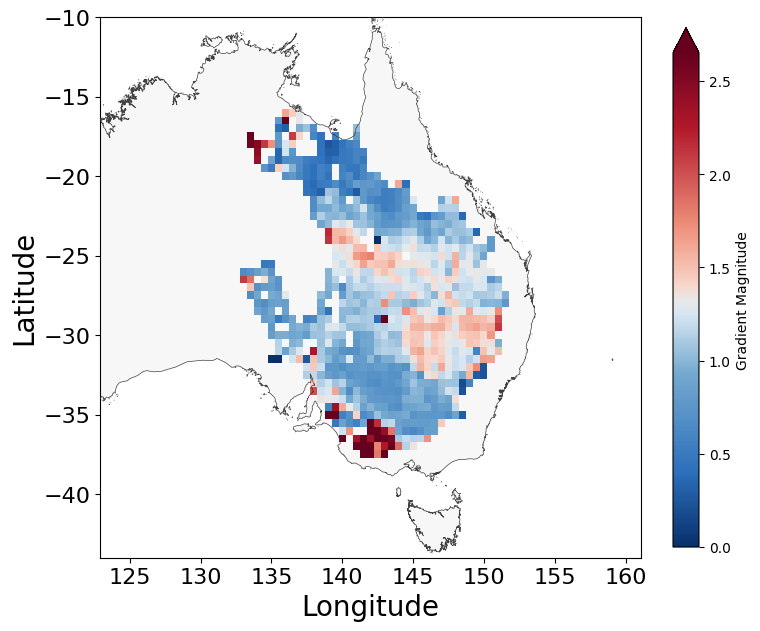}
        \caption{Locust}
        \label{fig:gradient_mag_locust}
    \end{subfigure}
    \caption{Magnitude of spatial gradients for COVID-19 and locust case studies. Higher values indicate where the margin changes most rapidly across space. The fruit fly case study was excluded due to the sparse spatial distribution of observations.}
    \label{fig:gradient_mag}
\end{figure}

A useful property of the proposed model is that the coefficients of the local linear estimator provide a direct description of how the learned margin varies across the landscape. To assess whether these coefficients provide meaningful insight into the structure learned by KERMIT-Boost, they were extracted for the COVID-19 and locust case studies, spatially aggregated into grid cells, and averaged over time. The fruit fly case study was excluded due to its limited spatial coverage. The parameters $\beta_2$ and $\beta_1$ are the rate of change in the margin with respect to longitude and latitude, where positive values indicate eastward and northward increases. The magnitude of the spatial gradients, averaged over time, identifies regions of the greatest rates of change (Figure~\ref{fig:gradient_mag}). This may help to delineate transitions between regions or regimes. In the COVID-19 case study, the magnitude of the gradients tends to be higher in eastern Europe near national borders, reflecting transitions between countries, where legislation, health-care systems and reporting practices differed. Within England, the gradient magnitude increases sharply toward London, which is consistent with the disproportionately high COVID-19 death rate relative to surrounding regions \citep{phe2020disparities}. Similarly, in the locust case study, gradient magnitudes tend to be higher extending from north-west to south-east Queensland, suggesting a transition between regions. This pattern is broadly consistent with the known distribution of persistent spur-throated locust populations, which prefer warmer and more humid regions of Australia \citep{daff_spurthroated}. Gradients for the latitude, longitude and time can be seen individually in Appendix \ref{app:neighbourhood_gradient}. \\

The spatial aggregation of the locust data was varied to assess whether the performance of KERMIT-Boost was sensitive to the spatial scale of the response. Across all spatial aggregations of locust presence, KERMIT-Boost achieved the smallest loss which was significantly different from the forecast loss of all other models (Table~\ref{tab:loss_locust_resolution}). XGBoost outperformed the post-hoc method for the larger resolutions of $0.25^\circ$ and $0.5^\circ$, whereas the reverse was observed at $0.05^\circ$. Changes in spatial aggregation affected the methods differently. Reducing the aggregation size resulted in lower loss for KERMIT-Boost and higher loss for XGBoost (Table~\ref{tab:loss_locust_resolution}). In contrast, post-hoc performance did not vary monotonically with resolution, achieving its lowest loss at the finest spatial scale; its worst performance occurred at $0.25^\circ$. When considering alternative performance metrics, changing the spatial resolution affected the overall performance of all methods, with coarser aggregations yielding higher average precision and $F_\beta$ scores for all methods (Table~\ref{tab:results_locust_resolution}). When considering both the loss or classification metrics reported in Tables~\ref{tab:loss_locust_resolution} and \ref{tab:results_locust_resolution}, there was a consistent increase in the relative performance of KERMIT-Boost over XGBoost as the aggregation size decreased. Across all spatial aggregations, improvements in $F_\beta$ scores for KERMIT-Boost relative to XGBoost tended to be greatest towards the middle of the precision-recall curve and gradually diminished towards the tails, as $\beta$ moved away from one.

\begin{table}[H]
\centering
\caption{Pairwise Diebold-Mariano comparisons for different spatial aggregations of locust presence. $\Delta$ is the mean of the difference in loss between models A and B, $\pm$ the standard error (SE) across forecast origins. DM is the Diebold-Mariano statistic. $p$-values are Holm-adjusted. Loss is mean square error for COVID-19, mean square error for fruit fly and log loss for locust. Bold and an asterisk indicates that the forecast loss was lower and the difference was significantly different from zero.}
\label{tab:loss_locust_resolution}
\footnotesize
\setlength{\tabcolsep}{3pt}
\begin{tabular}{l ccc ll c ccc}
\toprule
Resolution & \multicolumn{3}{c}{Mean loss} & Model A & Model B
  & Time & $\Delta \pm$ SE & DM & $p$ (Holm) \\
\cmidrule(lr){2-4}
 & KERMIT & XGBoost & Post-hoc & & & steps & & statistic & \\
\midrule
\multirow{3}{*}{$0.5^\circ$}
 & \multirow{3}{*}{\textbf{0.423}} & \multirow{3}{*}{0.631} & \multirow{3}{*}{0.765}
 & \textbf{KERMIT*} & XGBoost
 & \multirow{3}{*}{1815}
 & $0.208 \pm 0.014$ & $14.84$ & $<0.001$ \\
 & & & & \textbf{KERMIT*} & Post-hoc
 & & $0.342 \pm 0.018$ & $18.52$ & $<0.001$ \\
 & & & & Post-hoc & \textbf{XGBoost*}
 & & $-0.134 \pm 0.006$ & $-23.51$ & $<0.001$ \\
\midrule
\multirow{3}{*}{$0.25^\circ$}
 & \multirow{3}{*}{\textbf{0.412}} & \multirow{3}{*}{0.725} & \multirow{3}{*}{0.854}
 & \textbf{KERMIT*} & XGBoost
 & \multirow{3}{*}{1815}
 & $0.313 \pm 0.022$ & $14.21$ & $<0.001$ \\
 & & & & \textbf{KERMIT*} & Post-hoc
 & & $0.442 \pm 0.030$ & $14.95$ & $<0.001$ \\
 & & & & Post-hoc & \textbf{XGBoost*}
 & & $-0.129 \pm 0.009$ & $-14.59$ & $<0.001$ \\
\midrule
\multirow{3}{*}{$0.05^\circ$}
 & \multirow{3}{*}{\textbf{0.349}} & \multirow{3}{*}{0.797} & \multirow{3}{*}{0.612}
 & \textbf{KERMIT*} & XGBoost
 & \multirow{3}{*}{1815}
 & $0.447 \pm 0.026$ & $17.19$ & $<0.001$ \\
 & & & & \textbf{KERMIT*} & Post-hoc
 & & $0.262 \pm 0.017$ & $15.18$ & $<0.001$ \\
 & & & & \textbf{Post-hoc*} & XGBoost
 & & $0.185 \pm 0.009$ & $19.99$ & $<0.001$ \\
\bottomrule
\end{tabular}
\end{table}

\begin{table}[H]
    \centering
    \caption{Locust case study performance at three spatial resolutions of the response. Average precision and log loss are the mean $\pm$ standard error across 20 seeds. $F_\beta$ scores are means over seeds. The best value within each spatial aggregation is shown in bold.}
    \label{tab:results_locust_resolution}
    \small
    \setlength{\tabcolsep}{4pt}
    \resizebox{\textwidth}{!}{%
    \begin{tabular}{llcccccccc}
        \toprule
        & & & & \multicolumn{6}{c}{$F_\beta$} \\
        \cmidrule(lr){5-10}
        Resolution & Model & Average precision & Log loss & $\beta=1$ & $\beta=1.25$ & $\beta=1.5$ & $\beta=1.75$ & $\beta=2$ & $\beta=2.5$ \\
        \midrule
            \multirow{3}{*}{$0.5^\circ$}
           & \textbf{KERMIT} & $\mathbf{0.806 \pm 0.001}$ & $\mathbf{0.413 \pm 0.004}$ & \textbf{0.727} & \textbf{0.749} & \textbf{0.772} & \textbf{0.792} & \textbf{0.814} & \textbf{0.852} \\
           & Post-hoc     & $0.798 \pm 0.002$ & $0.750 \pm 0.094$ & 0.668 & 0.697 & 0.723 & 0.757 & 0.785 & 0.827 \\
           & XGBoost      & $0.803 \pm 0.002$ & $0.617 \pm 0.057$ & 0.716 & 0.740 & 0.765 & 0.790 & \textbf{0.814} & 0.851 \\
       \midrule
        \multirow{3}{*}{$0.25^\circ$}
           & \textbf{KERMIT} & $\mathbf{0.705 \pm 0.006}$ & $\mathbf{0.405 \pm 0.009}$ & \textbf{0.650} & \textbf{0.679} & \textbf{0.710} & \textbf{0.740} & \textbf{0.767} & \textbf{0.811} \\
           & Post-hoc     & $0.694 \pm 0.005$ & $0.835 \pm 0.103$ & 0.624 & 0.659 & 0.695 & 0.727 & 0.756 & 0.805 \\
           & XGBoost      & $0.698 \pm 0.005$ & $0.702 \pm 0.079$ & 0.635 & 0.666 & 0.700 & 0.731 & 0.758 & 0.803 \\
        \midrule
        \multirow{3}{*}{$0.05^\circ$}
            & \textbf{KERMIT} & $\mathbf{0.633 \pm 0.003}$ & $\mathbf{0.345 \pm 0.002}$ & \textbf{0.588} & \textbf{0.620} & \textbf{0.653} & \textbf{0.686} & \textbf{0.718} & \textbf{0.770} \\
            & Post-hoc & $0.613 \pm 0.006$ & $0.604 \pm 0.089$ & 0.561 & 0.586 & 0.622 & 0.660 & 0.690 & 0.742 \\
            & XGBoost & $0.615 \pm 0.009$ & $0.788 \pm 0.110$ & 0.548 & 0.582 & 0.621 & 0.658 & 0.691 & 0.746 \\

        \bottomrule
    \end{tabular}
    }
\end{table}

\begin{figure}[H]
  \centering
  \includegraphics[width=1\linewidth]{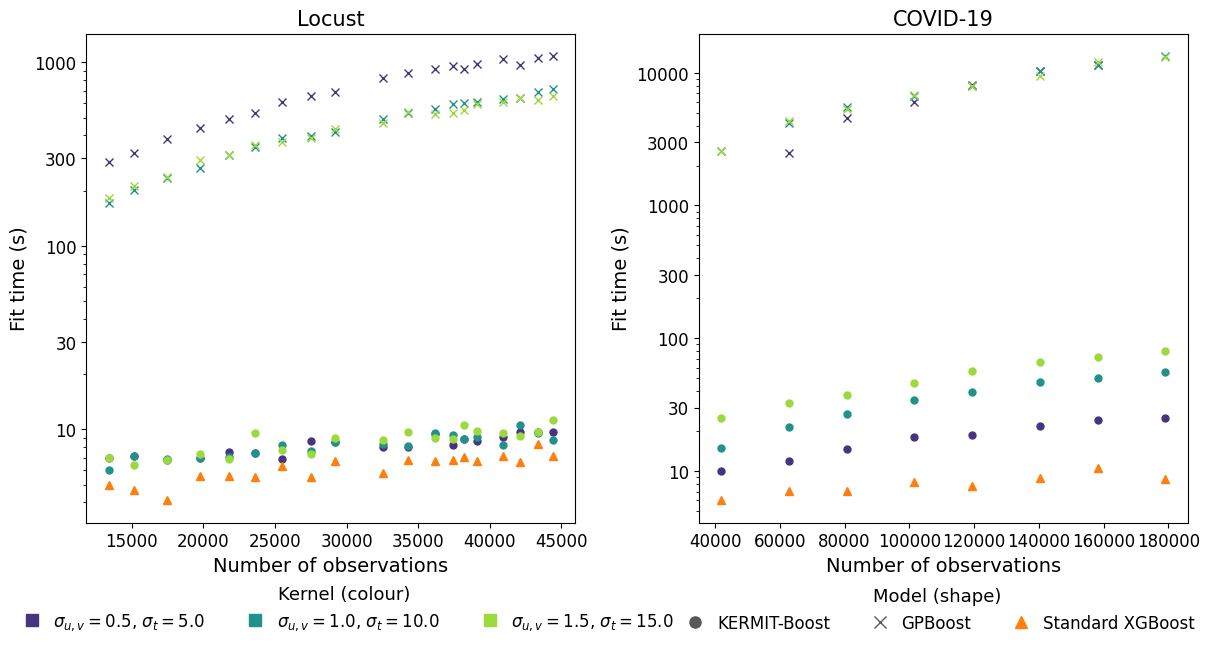}
    \caption{Model training time on GPU across varying spatial and temporal bandwidths. Spatial bandwidth is expressed in degrees and temporal bandwidth in days.}
  \label{fig:train_time}
\end{figure}

The computational cost of the models was evaluated to determine whether KERMIT-Boost remained computationally feasible in practice and to quantify the additional runtime relative to the original model (Figure \ref{fig:train_time}). Training time was recorded across a range of kernel bandwidths to examine how computational cost changes with the neighbourhood size. Although this was performed for the locust and COVID-19 case studies, the fruit fly case study was excluded due to insufficient sample size. KERMIT-Boost was consistently slower to train than standard XGBoost, with runtime increasing as the number of observations within the neighbourhood increased. Nevertheless, its computational scaling with the total number of observations followed a similar trend to XGBoost. Although the additional computations introduce an overhead, precomputing the linear operator as a single upfront cost helps keep this manageable. Importantly, KERMIT-Boost remained substantially faster to train than GPBoost despite using the Vecchia approximation and a relatively small neighbourhood of 15 neighbours. Neighbourhood size is a key determinant of Vecchia's computational cost, making this a deliberately optimistic configuration. Consequently, fitting GPBoost under the same experimental methodology was computationally infeasible for comparing performance on the real case study datasets with the available resources. \\

\section{Discussion}
Across all case studies, the modified objective function (KERMIT-Boost) outperformed XGBoost, and the post-hoc smoothing method showed variable performance (Table \ref{tab:results}). The relative performance gains achieved by KERMIT-Boost were most pronounced in case studies with variable sampling locations and times. For example, the relative improvements over the baseline XGBoost model were largest for the locust case study, where both sampling locations and times varied, followed by the fruit fly case study, where locations were partially fixed but sampling occurred at irregular intervals. The smallest relative improvements were observed for the COVID-19 case study, where observations were collected at fixed locations on a regular two week schedule. One possible explanation for this trend is that tree-based models can learn location specific effects when observations are repeatedly collected from the same sites. Models may learn these location specific effects to compensate for omitted environmental or contextual variables that would otherwise explain the variance in the response. However, in applications such as locust surveillance, where observations are collected from continually changing locations and at irregular intervals, gradient boosted decision trees cannot readily infer contextual information from the sampling location itself. Consequently, information from recent neighbouring observations becomes increasingly valuable, which may explain the larger relative gains achieved by KERMIT-Boost, as it incorporates information from neighbouring observations directly at inference time through the spatiotemporal smoothing operator $M$. \\

Alternatively, the relative performance gains observed across the case studies could reflect differences in the underlying mechanisms of spatial spread. For example, locust populations primarily disperse through self-propelled movement, resulting in spread that is more directly governed by biological and environmental drivers. In contrast, fruit fly dispersal, while occurring locally through natural movement, can be driven by human transport and supply chains. Similarly, human mobility through modern transport networks can act as a vector for infectious disease transmission, facilitating rapid geographic spread, as observed during the COVID-19 pandemic. These additional sources of spatial connectivity may introduce more complex and less locally constrained patterns of spread, potentially limiting the relative performance gains of KERMIT-Boost. However, it is important to remember that the framework is not restricted to the kernel specifications considered in this study, which were primarily intended to provide a simple and general representation of local spatiotemporal dependence. Alternative kernel specifications could be used to better represent these underlying mechanisms of spatial spread, biological dispersal processes or more complex spatial connectivity. Investigating these alternatives may provide opportunities for further improvements in predictive performance. Nevertheless, even with a simple kernel specification, KERMIT-Boost continued to demonstrate improvements in forecasting performance across these case studies. \\

Performance improvements were observed across a broad range of sampling structures, both between and within case studies, as illustrated in Figure \ref{fig:loss_spatial_comparison}. Additionally, this improvement was refelcted in the spatial aggregation of residuals, which generally showed reduced or similar residual structure (Figure \ref{fig:spatial_residuals}, Appendix \ref{app:spatial_residuals}). The diversity of real-world spatiotemporal structures represented across these case studies provides a broad empirical assessment of the method's performance, and was considered sufficient for the present investigation without requiring an additional simulation study. Although KERMIT-Boost consistently improved performance, the variability in neighbourhood structure and density for the COVID-19 case study may be another contributing factor to the smaller relative performance gains over XGBoost. Nevertheless, the statistically significant performance gains observed across case studies suggest that the proposed non-parametric local estimator is sufficiently flexible to provide practical benefits across a range of spatiotemporal sampling conditions. \\

Understanding how the margin changes across the landscape may support decisions about where sampling effort could be reduced or redirected when monitoring locust presence. More generally, these spatial and temporal margin gradients provide a basis for deriving other quantities, such as the local velocity of the predicted margin surface, highlighting the potential for KERMIT-Boost to provide information beyond the predictions themselves. To assess whether the local coefficients provided useful insight into the structure learned by KERMIT-Boost, the coefficients of the local linear estimator were extracted and examined across the landscape for the locust and COVID case studies in Figure \ref{fig:gradient_mag}. The coefficients indicated clear transitions consistent with persistent locust locations and national borders in Europe. In principle, similar information could be obtained from a standard XGBoost model by predicting at individual points and taking finite differences. However, the output of a tree ensemble is piecewise constant, and finite differences between neighbouring points can therefore produce artificially large gradients wherever adjacent points are assigned to different leaves. In contrast, each coefficient of the kernel regression is estimated by weighted least squares over the entire neighbourhood, smoothing over these discontinuities and yielding a lower-variance estimate of the local slope. Given that the kernel-weighted local linear estimator is performed over geographic coordinates, the resulting slope reflects the change in the margin across the landscape, including changes in environmental covariates, rather than the partial effect of a coordinate as a feature. \\

Locust observations were aggregated at several spatial resolutions to assess whether relative model performance was sensitive to the spatial scale of the response (Table \ref{tab:loss_locust_resolution}). The relative performance gains achieved by KERMIT-Boost increased across all performance metrics as the aggregation resolution decreased (Table \ref{tab:results_locust_resolution}). This is consistent with the bias-variance trade-off associated with selecting a spatial resolution for presence classification. The finest resolutions produce noisier responses, whereas coarser aggregations reduce noise at the cost of spatial detail \citep{cressie2015statistics}. The benefit of smoothing should be greatest when individual observations are noisy, and consequently the advantage of KERMIT-Boost was expected to increase at finer resolutions, which is consistent with the observed results. This interpretation is further supported by the post-hoc smoothing method, which generally performed worse than XGBoost at coarser resolutions before outperforming XGBoost at the finest resolution. \\

Beyond the relative performance improvements, absolute performance of all models generally decreased as the aggregation size decreased (Table \ref{tab:results_locust_resolution}). In contrast, KERMIT-Boost's absolute log loss improved at finer resolutions. Since log loss strongly penalises overconfident incorrect predictions, this suggests that XGBoost is more confidently wrong at finer resolutions. The narrowing performance gap between XGBoost and KERMIT-Boost as $\beta$ increases in the $F_\beta$ score is consistent with this interpretation. As $\beta$ increases, the score places greater emphasis on recall and less on precision, reducing the relative contribution of false positives. Consequently, the metric becomes less sensitive to the overconfident false-positive predictions that KERMIT-Boost's neighbourhood corrections may help mitigate. One possible explanation is that, at finer aggregations, the environmental predictors are noisier and capture localised conditions that are not representative of broader suitability for large locust populations. For example, a localised weather event may create apparently favourable conditions in a cell, but without an existing population or more widespread favourable conditions supporting population growth, this may be insufficient to produce a detectable locust band. Without accounting for spatiotemporal dependence, XGBoost may interpret these locally favourable conditions as strong evidence of locust presence. In contrast, KERMIT-Boost's neighbourhood corrections smooth the local variability, tempering overconfident predictions. \\

It is unclear why reducing the aggregation size from $0.5^\circ$ to $0.25^\circ$ resulted in worse performance for post-hoc smoothing and only marginal improvement for KERMIT-Boost, particularly given the larger gains observed at $0.05^\circ$ (Table \ref{tab:results_locust_resolution}). This pattern was not observed for XGBoost, suggesting it may be specific to approaches that account for spatiotemporal dependence. This may result from a mismatch between the aggregation scale and the underlying biological processes governing locust presence. For example, $0.5^\circ$ cells may be sufficiently coarse to capture regional presence, while $0.05^\circ$ cells may better resolve localised locust bands, with $0.25^\circ$ representing an intermediate scale that captures neither effectively. Further investigation is needed to determine whether this reflects a genuine ecological scale effect or sampling variability. \\

Despite these advances, several limitations of KERMIT-Boost remain. Although it addresses issues associated with the stationary covariance functions used in GPBoost, it is not entirely free from global modelling choices. The local linear estimator can accommodate regional differences because estimates are based solely on nearby observations, although its robustness depends on the comparability of local sampling structures. The adaptive credibility weighting $\tilde \alpha$ accounts for variations in local sampling support, but remains governed by the global parameter $\kappa$. Consequently, regions with fundamentally different sampling processes may be assigned excessive or insufficient credibility. Similarly, a globally specified kernel bandwidth may be inappropriate where the spatial or temporal scale of sampling processes vary substantially across regions. Future work could investigate locally adaptive parameterisation. This might include alternative methods to selecting $\kappa$ than through hyperparameter tuning that more closely align to traditional credibility ratios. For example, $\kappa$ could be defined as a variance ratio based on the variance of the local linear estimator’s coefficients, giving a more statistically principled measure of local credibility. Beyond locally adaptive parameterisation, further work could investigate relaxing the current assumption of spatial and temporal kernel separability or incorporating dispersion kernels to better capture the underlying spatiotemporal dependence structures. A further extension could explicitly accommodate point-process data through self exciting mechanisms where observed events increase the expected intensity of subsequent events nearby in space and time. This is particularly relevant to locust presence, where detections may indicate an increased likelihood of subsequent nearby occurrences. The extension may need to distinguish between predicted margins for unobserved outcomes and those corresponding to realised events, which can be used as excitation signals. This distinction would prevent the model from self exciting based on hypothetical predictions while allowing observed events to inform subsequent forecasts.

\section{Conclusion}
Directed kernel regression of gradient boosted margins improved predictive performance across the case studies. For classification, these improvements were most apparent at finer spatial resolutions and in reducing over prediction. Beyond predictive performance, the local kernel regression coefficients provide an interpretable description of how the learned margin varies across the landscape, offering spatial and temporal information that is not directly available from a standard gradient boosted decision tree model. Together, these results demonstrate that KERMIT-Boost provides a viable extension of gradient boosted trees for spatiotemporal forecasting. \\

\section*{CRediT authorship contribution statement}
\textbf{Waters E:} Conceptualization, Data curation, Formal analysis, Investigation, Methodology, Project administration, Software, Visualization, Writing -- original draft, Writing -- review \& editing.
\textbf{Mengersen K:} Conceptualization, Methodology, Supervision, Writing -- review \& editing.
\textbf{Abolghasemi M:} Supervision, Methodology, Writing -- review \& editing.
\textbf{Mathews K:} Data curation, Methodology, Project administration, Supervision, Writing -- review \& editing.
\textbf{Helmstedt K:} Conceptualization, Methodology, Supervision, Writing -- review \& editing.

\section{Acknowledgments}
The authors sincerely thank Allan Spessa from the Australian Plague Locust Commission and Vesna Gagic from the Department of Primary Industries for providing ground truth data for this study. Additionally, we would like to extend our thanks to both Edgar Santos-Fernandez and Dan Li at the Queensland University of Technology for their suggestions and feedback. 

\section{Funding Information}
This was an internally funded DPI project that supported EW and KLM. Contributions of KM and KH were supported by Securing Antarctica’s Environmental Future.

\section{Data Availability}
The Google COVID-19 Open-Data repository \citep{Wahltinez2020} is publicly available. The raw Locust dataset is not publicly available but requests for access can be addressed to the director of Australian Plague Locust Commission. Due to the confidential nature of the Queensland Fruit Fly data, the dataset is not publicly available and may only be accessed through an appropriate research collaboration with the Queensland Government Department of Primary Industries. 

\bibliography{references}
\bibliographystyle{apalike}

\clearpage
\appendix

\section{Predictors}
\label{ap:predictors}

 \subsection{COVID-19}
 
{\footnotesize
\setlength{\tabcolsep}{3pt}
\begin{longtable}{@{}p{6cm} p{4cm} p{5.0cm}@{}}
\caption{Predictors used for the COVID-19 case study. The response is
deaths two weeks after the prediction date. All predictors were obtained
from the Google COVID-19 Open Data repository \citep{Wahltinez2020}.}
\label{tab:covid_predictors} \\
\toprule
\textbf{Variable} & \textbf{Lags or Aggregation} & \textbf{Description} \\
\midrule
\endfirsthead
\toprule
\textbf{Variable} & \textbf{Lags or Aggregation} & \textbf{Description} \\
\midrule
\endhead
\midrule
\multicolumn{3}{r}{\emph{Continued on next page}} \\
\endfoot
\bottomrule
\endlastfoot

New confirmed cases, deaths, tests and recoveries & On prediction date; mean over prior 2, 4 and 8 weeks & \\
\addlinespace
New hospitalised, intensive care, and ventilator patients & On prediction date; mean over prior 2, 4 and 8 weeks &  \\
\addlinespace 
Cumulative hospitalised, intensive care and ventilator patients &
On prediction date & Running total since the start of the record \\
\addlinespace
Population, rural population, urban population & Static & Counts \\
\addlinespace
 Population density & Static & People per km$^2$ \\
\addlinespace
Population aged 0-9, 10-19, 20-29, 30-39, 40-49, 50-59, 60-69, 70-79, 80 and older & Static &
Counts per age band \\
\addlinespace
Latitude, longitude, elevation & Static & Location centroid; elevation in metres \\
\addlinespace
Total area, rural area, urban area & Static & km$^2$ \\
\addlinespace
GDP, GDP per capita & Static & US dollars \\
\addlinespace
Human development index, human capital index & Static & Composite indices \\
\addlinespace
Smoking prevalence, diabetes prevalence, infant mortality rate, life
expectancy, pollution mortality rate, comorbidity mortality rate &
Static & Population health indicators \\
\addlinespace
Nurses, physicians, hospital beds & Static & Per 1000 people \\
\addlinespace
Health expenditure, out-of-pocket health expenditure & Static & US dollars \\
\addlinespace
School closing, workplace closing, public transport closing & On prediction date &
Ordinal score of closure level \\
\addlinespace
Public events cancellation, gathering restrictions, stay-at-home 
requirements, internal movement restrictions, international travel controls & On prediction date & Ordinal score of restriction level \\
\addlinespace
Income support, debt relief & On prediction date & Ordinal score of support level \\
\addlinespace
Fiscal measures, international support, emergency healthcare investment, vaccine investment &
On prediction date &  \\
\addlinespace
Public information campaigns, testing policy, contact tracing, facial coverings, vaccination policy & On prediction date & Ordinal score of policy level \\
\addlinespace
Stringency index & On prediction date & Composite index, 0-100  \\
\addlinespace
Mean temperature, minimum temperature, maximum temperature, dew point,
rainfall, snowfall, relative humidity &
On prediction date &
Temperatures and dew point in \textdegree C, rainfall and snowfall in mm \\
\addlinespace
Mobility: retail and recreation, grocery and pharmacy, parks, transit stations, workplaces, residential & On prediction date & Percentage change in visits relative to a pre-pandemic baseline \\
 
\end{longtable}
}

\subsection{Locust}

{\footnotesize
\setlength{\tabcolsep}{3pt}
\begin{longtable}{@{}p{5cm} p{5cm} p{5cm}@{}}
\caption{Predictors used for the locust case study. Aggregated values
are means over the stated window, counted backwards from the prediction
date, so the four aggregations cover non-overlapping three-week blocks.}
\label{tab:locust_predictors} \\
\toprule
\textbf{Variable} & \textbf{Lags or aggregation} & \textbf{Source} \\
\midrule
\endfirsthead
\toprule
\textbf{Variable} & \textbf{Lags or aggregation} & \textbf{Source} \\
\midrule
\endhead
\midrule
\multicolumn{3}{r}{\emph{Continued on next page}} \\
\endfoot
\bottomrule
\endlastfoot
Rainfall, vapour pressure, maximum temperature, minimum temperature,
solar radiation, pan evaporation & Observation on prediction date; mean over 0-3, 3-6, 6-9 and 9-12 weeks prior & SILO \citep{RN61} \\
\addlinespace
Pasture Growth index & Observation on prediction date; mean over 0-3, 3-6, 6-9 and 9-12 weeks prior & Long Paddock \citep{RN58} \\
\addlinespace
Wind (eastward and northward components at 10\,m) & Observation on prediction date; mean over 0-3, 3-6, 6-9 and 9-12 weeks prior & ERA5 \citep{hersbach2020era5} \\
\addlinespace
Location (latitude, longitude) & Static & Australian Plague Locust Commission Records \\
\addlinespace
Numeric date, year, and day of year (sine and cosine) & Prediction date & Australian Plague Locust Commission Records \\
\addlinespace
K\"oppen climate class & Static & \citep{peel2007updated} \\
\addlinespace
Land cover class & Static & \citep{owers2022operational, DEA_landcover2, lucas2019land} \\
\addlinespace
Forest indicator & Static & \citep{Forests_of_Australia_2023} \\
\addlinespace
Prior adult locust records: number of sightings, mean and maximum
density, Life Cycle S, presence rate, distance to nearest record, days since last record & Summarised over the previous 4 and 12 weeks, within 100 and 250\,km & Australian Plague Locust Commission Records \\
\end{longtable}
}

\subsection{Fruit Fly}
{\footnotesize
\setlength{\tabcolsep}{3pt}
\begin{longtable}{@{}p{5cm} p{5cm} p{5cm}@{}}
\caption{Predictors used for the fruit fly case study. Aggregated values
are means over the stated window, counted backwards from the prediction
date, so the four aggregations cover non-overlapping three-week blocks.}
\label{tab:fruitfly_predictors} \\
\toprule
\textbf{Variable} & \textbf{Lags or aggregation} & \textbf{Source} \\
\midrule
\endfirsthead
\toprule
\textbf{Variable} & \textbf{Lags or aggregation} & \textbf{Source} \\
\midrule
\endhead
\bottomrule
\endlastfoot
Rainfall, vapour pressure, maximum temperature, minimum temperature,
solar radiation, pan evaporation & Observation on prediction date; mean over 0-3, 3-6, 6-9 and 9-12 weeks prior & SILO \citep{RN61} \\
\addlinespace
Pasture Growth index & Observation on prediction date; mean over 0-3, 3-6, 6-9 and 9-12 weeks prior & Long Paddock \citep{RN58} \\
\addlinespace
Location (latitude, longitude) & Observation on prediction date & Queensland Department of Primary Industries \\
\addlinespace
Numeric date &  &  \\
\addlinespace
Trap lure type &  & Queensland Department of Primary Industries \\
\end{longtable}
}

\section{Computational Environment}
\label{ap:pc_env}

{\footnotesize
\begin{table}[H]
\centering
\caption{Hardware and operating system used for analyses.}
\label{tab:hardware}
\begin{tabular}{ll}
\hline
\textbf{Component} & \textbf{Specification} \\
\hline
CPU & Intel Xeon Platinum 8260 @ 2.40\,GHz \\
 & (36 physical cores, 72 logical cores) \\
RAM & 478\,GB available \\
GPU & 2 $\times$ NVIDIA RTX A6000 (48\,GB VRAM each) \\
NVIDIA driver & 596.71 (CUDA 13.2) \\
Operating system & Ubuntu 24.04.4 LTS (WSL2, kernel 6.18.58.1) \\
Architecture & x86\_64 \\
\hline
\end{tabular}
\end{table}

\begin{table}[H]
\centering
\caption{Software environment and key package versions.}
\label{tab:software}
\begin{tabular}{ll}
\hline
\textbf{Software} & \textbf{Version} \\
\hline
Python (CPython) & 3.12.3 \\
CUDA (PyTorch build) & 12.4 \\
\hline
NumPy & 2.2.6 \\
SciPy & 1.15.3 \\
pandas & 2.3.3 \\
GeoPandas & 1.1.3 \\
scikit-learn & 1.7.2 \\
XGBoost & 3.2.0 \\
LightGBM & 4.6.0 \\
PyTorch & 2.6.0 \\
statsmodels & 0.14.6 \\
Optuna & 4.7.0 \\
\hline
Matplotlib & 3.10.8 \\
seaborn & 0.13.2 \\
rasterio & 1.5.0 \\
xarray & 2025.11.0 \\
Shapely & 2.1.2 \\
pyproj & 3.7.2 \\
\hline
\end{tabular}
\end{table}
}

\section{Neighbourhood Gradient}
\label{app:neighbourhood_gradient}

\begin{figure}[H]
  \centering
  \begin{subfigure}[b]{\linewidth}
    \centering
    \includegraphics[width=\linewidth]{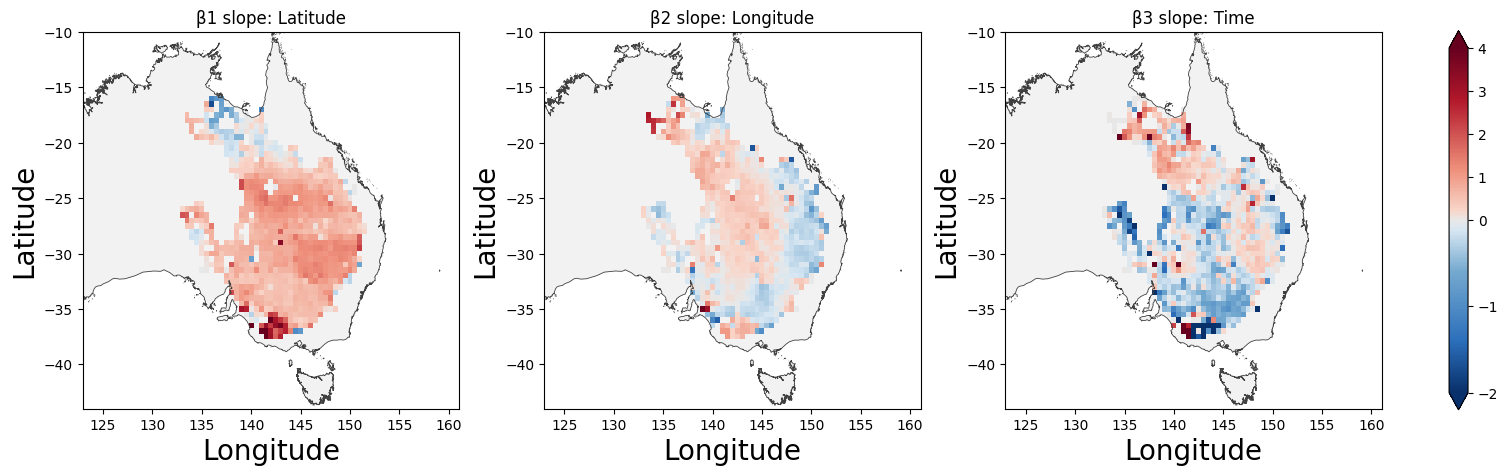}
    \caption{Locust (Australia)}
    \label{fig:neighbourhood_gradient_locust}
  \end{subfigure}

  \vspace{1em}

  \begin{subfigure}[b]{\linewidth}
    \centering
    \includegraphics[width=\linewidth]{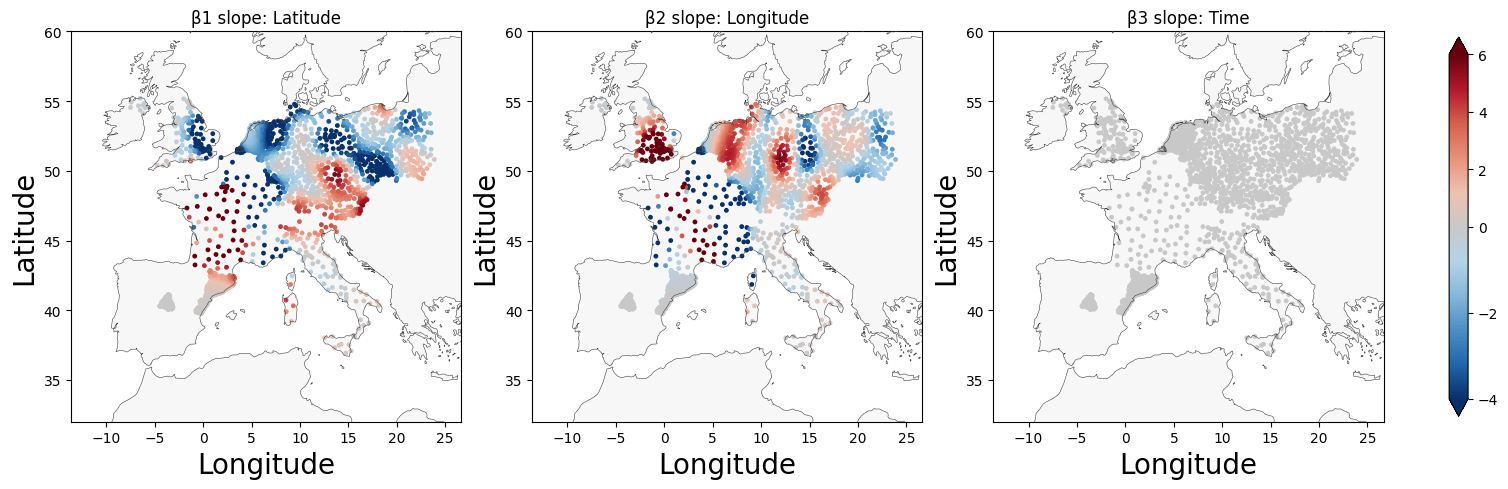}
    \caption{COVID-19 (Europe)}
    \label{fig:neighbourhood_gradient_covid}
  \end{subfigure}

  \caption{Parameter estimates from the kernel-weighted local linear fit from KERMIT-Boost for (a)~the locust model and (b)~the COVID-19 model. They represent the local rates of change of the model margin with respect to latitude (left), longitude (centre) and time (right), averaged over all time steps within each grid cell. Positive values (red) show where the predicted margin increases northward, eastward or over time. Negative values (blue) show where it decreases.}
  \label{fig:neighbourhood_gradient}
\end{figure}

The kernel-weighted local linear fit returns, at each location, a local intercept and the local rates of change of the model margin with respect to latitude ($\beta_1$), longitude ($\beta_2$) and time ($\beta_3$). A positive coefficient means the margin increases northward, eastward or over time, and a negative coefficient means it decreases. A local maximum along a direction appears where the coefficient changes sign from positive to negative. For the locust model (Figure~\ref{fig:neighbourhood_gradient_locust}), $\beta_2$ changes sign in central Queensland and New South Wales, indicating a local maximum of the margin with respect to longitude there. Similarly, $\beta_1$ changes sign in northern Queensland and the Northern Territory, indicating a local maximum with respect to latitude. In the COVID-19 model (Figure~\ref{fig:neighbourhood_gradient_covid}), the longitude coefficient $\beta_2$ changes around Berlin, close to the German-Polish border. The latitude coefficient $\beta_1$ changes around Czechia, with the margin increasing northward toward Poland and Germany. The temporal gradient for the COVID-19 case study is zero because the neighbourhood size in this seed only included the preceding timestep.

\section{Spatial Residuals}
\label{app:spatial_residuals}

\begin{figure}[H]
  \centering
  \includegraphics[width=0.8\linewidth]{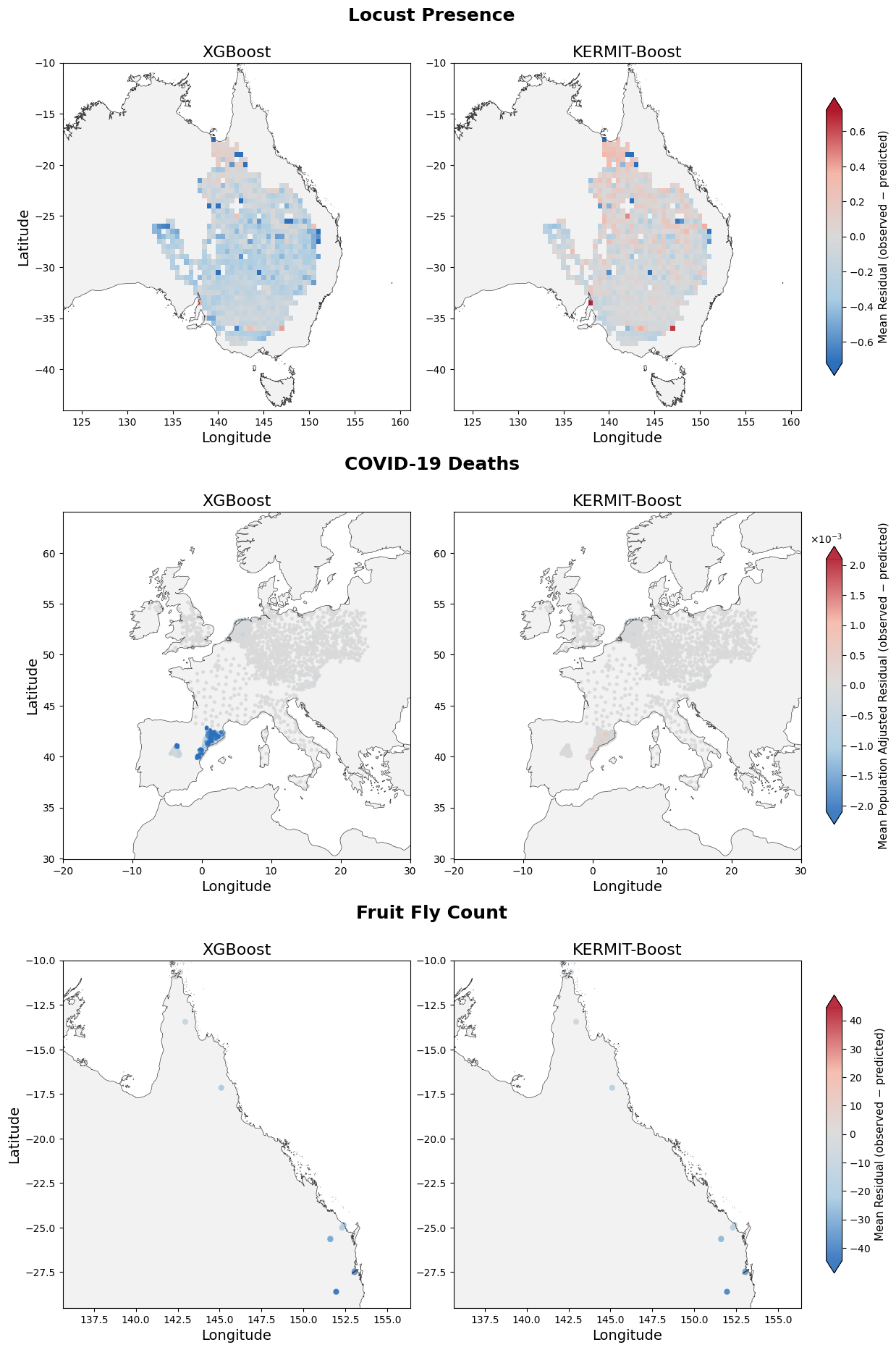}
    \caption{Spatial distribution of mean residuals for XGBoost (left) and KERMIT-Boost (right) across the locust presence (top), COVID-19 deaths (middle) and fruit fly count (bottom) case studies. Residuals are averaged over time at each location, and COVID-19 residuals are population-adjusted. Red indicates underprediction and blue overprediction.}
     \label{fig:spatial_residuals}
\end{figure}

\end{document}